%% file: main.tex
\documentclass[10pt,twocolumn]{article} % double column
\usepackage{preprint}
\colortheme{green} % green, blue

\input{preamble}

\runningtitle{Mumcu et al.}
\ptitle{SceneVAU-Bench: Benchmarking Scene-Specific Video Anomaly Understanding}

\definecolor{titlegreen}{HTML}{15803D}
\definecolor{modernred}{HTML}{B91C1C}

\authormarkerstyle{tag}
\affiliationcolor{USF}{titlegreen}
\affiliationcolor{MERL}{modernred}

\pauthor{Furkan Mumcu}{USF}{furkan@usf.edu}
\pauthor{Lokman Bekit}{USF}{}
\pauthor{Nghia T. Nguyen}{USF}{}
\pauthor{Michael J. Jones}{MERL}{}
\pauthor{Anoop Cherian}{MERL}{}
\pauthor{Yasin Yilmaz}{USF}{}
\paffiliations{%
  \textsuperscript{\textcolor{titlegreen}{\scriptsize\sffamily\bfseries\upshape USF}}\,Department of Electrical Engineering, University of South Florida
  \\
  \textsuperscript{\textcolor{modernred}{\scriptsize\sffamily\bfseries\upshape MERL}}\,Mitsubishi Electric Research Laboratories%
}

\input{0_abstract}

\begin{document}

\makepreprinttitle

\begin{figure*}[t]
    \centering
    \includegraphics[width=\textwidth]{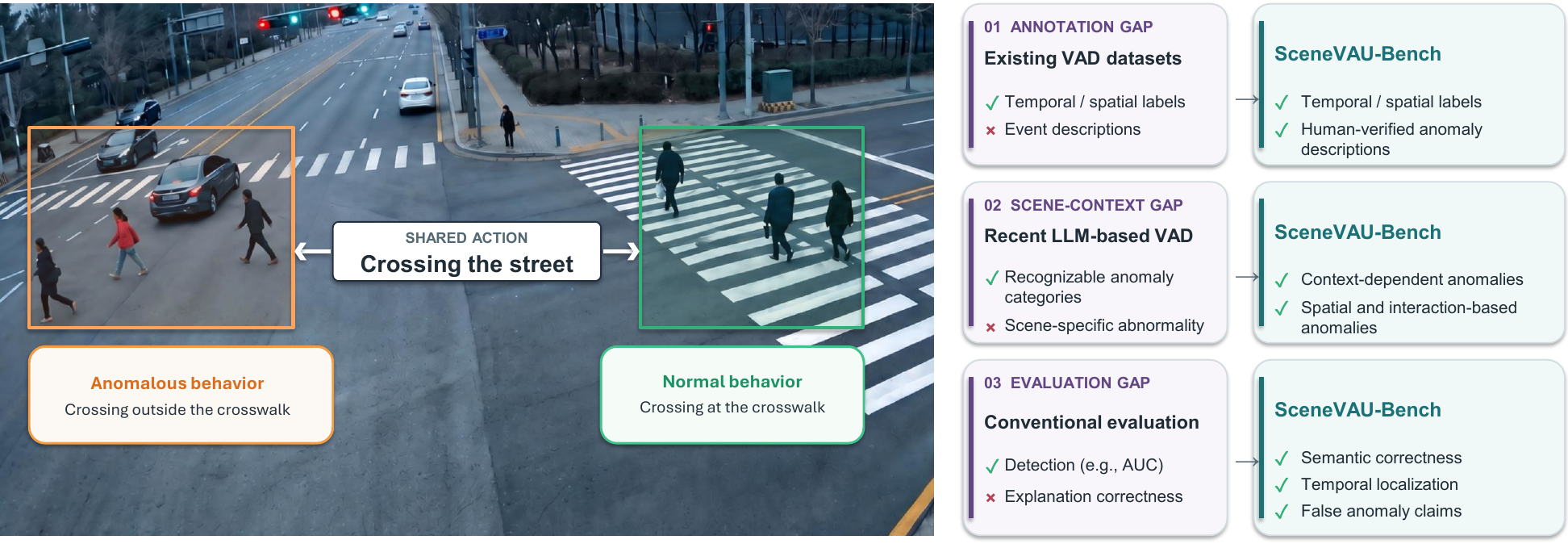}
    \caption{\textbf{Motivation and overview of SceneVAU-Bench.}
    Left: The same activity can be normal or anomalous depending on its spatial and scene-specific context.
    Right: Existing single-scene VAD datasets generally lack semantic anomaly descriptions, while many LLM-based VAD methods do not provide explicit spatial localization.
    SceneVAU-Bench addresses these annotation and evaluation gaps through human-verified anomaly descriptions, available object-level references, and a unified evaluation protocol assessing semantic correctness, anomaly-type agreement, temporal localization, and false anomaly claims.}
    \label{fig:main}
\end{figure*}

\input{1_intro}
\input{2_related}
\input{3_sceneVau}

\input{4_eval}
\input{5_sceneVAU}

\input{6_end}

\bibliographystyle{plainnat}
\bibliography{references}

\clearpage
\onecolumn
\startcontents[appendix]

\begingroup
\normalsize
\setlength{\parskip}{0pt}
\setlength{\baselineskip}{11.5pt}
\vspace{-2mm}

\section*{Appendix Contents}
\printcontents[appendix]{}{1}{
    \setcounter{tocdepth}{2}
}

\endgroup

\clearpage
\twocolumn
\appendix

\input{X_suppl}

\end{document}

%% file: preamble.tex
\usepackage{cuted}

\usepackage{booktabs}
\usepackage{multirow}

\usepackage{fancyvrb}
\usepackage{dsfont}
\newcommand{\ind}{\mathds{1}}

\usepackage{tabularx}
\usepackage{titletoc}

%% file: 0_abstract.tex
\pabstract{%

Video Anomaly Detection (VAD) has gained significant attention with the emergence of Large Language Models (LLMs) and Multimodal Large Language Models (MLLMs), enabling increasingly sophisticated anomaly understanding. However, recent approaches predominantly focus on multi-scene benchmarks featuring recognizable anomaly categories, often overlooking the more challenging problem of detecting deviations from scene-specific normal behavior. Moreover, existing evaluations largely emphasize anomaly recognition and temporal detection, with limited attention to spatial localization, object tracking, and contextual understanding. To address these limitations, we introduce SceneVAU-Bench, a benchmark for scene-specific Video Anomaly Understanding (VAU). We enrich established single-scene VAD datasets with natural-language anomaly descriptions and evaluate twelve existing methods across multiple dimensions of anomaly understanding. Our results reveal significant limitations in current approaches, highlighting the gap between recognizing anomalous actions and accurately detecting, localizing, and explaining context-dependent anomalies.

\par\vspace{0.6em}

Project Page: \url{https://scenevaubench.github.io/}

}

%% file: 1_intro.tex
\section{Introduction}
\label{sec:introduction}

Video Anomaly Detection (VAD) has increasingly adopted Large Language Models (LLMs) and Multimodal Large Language Models (MLLMs) to detect and describe anomalous events \cite{lavad,vera,eventvad,holmesvau}. However, recent approaches predominantly focus on multi-scene benchmarks containing recognizable anomaly categories, such as fighting, robbery, and explosions. As highlighted in \cite{mumcu2026video}, this trend shifts VAD toward semantic action recognition while neglecting scene-specific normality. In real-world surveillance, anomalous behavior is often defined by the spatial and contextual characteristics of an individual scene. The same activity may be normal in one location but anomalous in another. Consequently, recognizing an action does not necessarily establish whether it constitutes an anomaly in the observed environment.

However, evaluating LLM-based VAD methods remains challenging due to limitations in existing datasets and evaluation protocols. Most established single-scene VAD datasets provide temporal or spatial anomaly annotations but lack natural-language descriptions of anomalous events. As a result, although recent methods increasingly generate semantic explanations, their evaluation still relies primarily on conventional detection metrics that do not assess whether the underlying anomalies are correctly identified and described. Moreover, most LLM-based VAD methods lack explicit spatial localization outputs, making it difficult to identify the objects or regions responsible for anomalous events. Conventional caption similarity metrics are also insufficient to reliably assess the correctness of generated anomaly descriptions. Together, these limitations motivate the need for a benchmark that jointly evaluates anomaly detection, spatial localization, and semantic understanding in scene-specific settings.

To address these limitations, we introduce \textbf{SceneVAU-Bench}, a benchmark for scene-specific Video Anomaly Understanding. We extend four established VAD datasets, Avenue, ShanghaiTech, StreetScene, and ComplexVAD \cite{semisup_lu2013abnormal,ds_shangai,ds_streetscene,mumcu2025complexvad}, with \textbf{504 human-verified anomaly captions}. Each annotation is manually reviewed following an LLM-assisted caption generation process. We evaluate \textbf{16 method and model configurations} using a unified protocol that measures caption similarity, semantic correctness, anomaly-type agreement, anomaly assertion, temporal localization, and false anomaly claims. We further provide a benchmark website and an extensible evaluation framework to facilitate reproducible comparisons and the integration of future methods.

Our results reveal substantial gaps between conventional caption metrics and anomaly understanding. Although zero-shot Qwen3.5 \cite{qwen35} achieves the highest BERTScore recall (0.486), its captions identify the correct anomalous event in only 25.5\% of cases according to our reference-based LLM judge. QVAD \cite{qvad} achieves the highest same-anomaly agreement (43.4\%), despite a considerably lower BERTScore recall (0.300). Similarly, LATERN \cite{latern} achieves 91.8\% anomaly assertion recall but only 19.1\% temporal segment recall at tIoU 0.5. These findings demonstrate that semantic similarity, anomaly identification, and temporal localization capture distinct capabilities that must be evaluated separately.

Our main contributions are:
\begin{itemize}
    \item We introduce \textbf{SceneVAU-Bench}, comprising 504 human-verified anomaly descriptions across four established scene-specific VAD datasets, with associated temporal annotations and available object-level references.

    \item We establish a unified evaluation protocol that separately assesses semantic correctness, anomaly-type agreement, caption similarity, anomaly assertion, temporal localization, and false anomaly claims.

    \item We evaluate 16 method and model configurations, exposing substantial discrepancies between conventional caption similarity, correct anomaly identification, and temporal localization on scene-specific VAD datasets.

    \item We provide a \textbf{public benchmark website and extensible evaluation framework}, enabling reproducible evaluation, standardized comparisons, and straightforward integration of new methods.
\end{itemize}

%% file: 2_related.tex
\section{Related Work}
\label{sec:related_work}

\noindent\textbf{Video Anomaly Detection and Understanding.}
Traditional VAD approaches model normal behavior in individual surveillance scenes, often using reconstruction or prediction errors to identify deviations \cite{ramachandra2020survey,unsup_hasan2016learning,semisup_liu2018future}. More recent research has increasingly adopted weak supervision, multi-scene learning, and pretrained vision-language representations \cite{sultani2018real,tian2021weakly,weakly_vadclip}. LLM- and MLLM-based approaches further extend VAD toward interpretable anomaly detection through language generation and reasoning. Representative methods include LAVAD, VERA, EventVAD, Flashback, AnomalyRuler, and Holmes-VAU \cite{lavad,vera,eventvad,flashback,anomalyruler,holmesvau, mumcu2026leveraging, mumcu2026language}. Recent methods additionally explore hierarchical reasoning, scene context, and agentic analysis \cite{li2026vadtree,latern,corevad,csivad,qvad}. Despite these advances, the reliance on general semantic knowledge and multi-scene evaluation can overlook scene-specific deviations from normal behavior, as discussed in \cite{mumcu2026video}. Our work evaluates these methods alongside zero-shot MLLM baselines \cite{qwen35,gemma4,llavavideo} on scene-specific anomaly understanding.

\noindent\textbf{VAU Datasets and Benchmarks.}
Established VAD datasets include Avenue, ShanghaiTech, StreetScene, and ComplexVAD \cite{semisup_lu2013abnormal,ds_shangai,ds_streetscene,mumcu2025complexvad}, while UCF-Crime and XD-Violence emphasize anomalies across diverse scenes \cite{sultani2018real,ds_xdviolence}. Recent benchmarks extend evaluation beyond anomaly detection. FineVAU evaluates fine-grained event, entity, and location understanding \cite{pereira2026finevau}, while VAGU and VALU investigate temporal grounding and semantic understanding \cite{gao2026vagu,valu}. CueBench explicitly addresses context-aware anomalies \cite{cuebench}, whereas Anom3W and TAU-Bench incorporate spatial grounding and anomaly instance tracking \cite{anom3w,tau_bench}. Other efforts investigate causal understanding, conversational evaluation, and instance-aligned explanations \cite{ds_cuva,ds_ecva,ds_vane,instance_aligned}. Unlike benchmarks primarily designed around new anomaly-understanding tasks, \textbf{SceneVAU-Bench} evaluates existing VAD methods on four established scene-specific datasets using human-verified event descriptions, a common evaluation protocol, and an extensible framework for future methods.

\noindent\textbf{Evaluation of Anomaly Descriptions.}
Conventional caption evaluation relies on lexical and semantic metrics such as BLEU, METEOR, ROUGE-L, CIDEr, and BERTScore \cite{papineni2002bleu,banerjee2005meteor,lin2004rouge,cider,bertscore}. However, textual similarity does not necessarily establish whether the correct anomalous event is identified. Recent evaluation approaches incorporate structured semantic assessment and LLM-based judging \cite{pereira2026finevau,clair,geval}. Building on these directions, we separately evaluate reference-based anomaly correctness, anomaly-type agreement, anomaly assertion, false anomaly claims, and temporal localization. Our protocol also accounts for differences in prediction-window duration, distinguishing event-aligned caption evaluation from temporal segment localization \cite{pointing_game,densecaption}. This enables analysis of the gap between plausible anomaly descriptions and accurate identification of the underlying anomalous events.

%% file: 3_sceneVau.tex
\section{SceneVAU-Bench: Dataset Construction}
\label{sec:scenevau}

SceneVAU-Bench extends four established single-scene Video Anomaly Detection (VAD) datasets with human-verified natural-language descriptions of anomalous events. The benchmark adopts a unified annotation structure across all four datasets, associating each anomalous event with its temporal interval, semantic description, and involved object tracks. This provides semantic and object-level ground truth for evaluating whether recent language-based VAD methods correctly identify, describe, and ground anomalous events.

\subsection{Datasets}
\label{sec:datasets}

We build SceneVAU-Bench on Avenue \cite{semisup_lu2013abnormal}, ShanghaiTech \cite{ds_shangai}, StreetScene \cite{ds_streetscene}, and ComplexVAD \cite{mumcu2025complexvad}. These datasets contain diverse anomalous activities, ranging from unusual pedestrian behavior to location-dependent violations and complex object interactions. Unlike multi-scene benchmarks organized around predefined anomaly categories, these datasets provide fixed-camera environments in which anomalous behavior can depend on scene-specific spatial and behavioral patterns.

We annotate a total of \textbf{504 anomalous events}, comprising 47 from Avenue, 130 from ShanghaiTech, 205 from StreetScene, and 122 from ComplexVAD. Each event is represented using a consistent annotation format that includes its natural-language description, temporal boundaries, and associated object tracks. This standardization enables evaluation across datasets without requiring dataset-specific annotation interfaces.

\subsection{Caption Annotation}
\label{sec:caption_annotation}

We adopt an LLM-assisted, human-verified annotation procedure. For each anomalous event, we use multimodal models from the Gemma and Qwen families to generate candidate descriptions from sampled video frames. Human annotators then inspect the event and candidate descriptions to determine the final caption.

Each caption is obtained through one of three procedures: (1) selecting an accurate candidate unchanged, (2) editing a candidate to correct or refine the anomalous behavior, or (3) manually writing a new description when the candidates fail to capture the event. All final captions undergo human review, including those selected without modification.

Table~\ref{tab:caption_provenance} summarizes the annotation provenance. Across the benchmark, 121 captions (24.0\%) match an LLM-generated candidate unchanged, 100 (19.8\%) are human-edited, and 283 (56.2\%) are classified as manually written. The distributions vary substantially across datasets. Avenue and ShanghaiTech retain more LLM-generated descriptions, whereas StreetScene and ComplexVAD require substantially more human intervention. These differences illustrate the limitations of relying exclusively on general-purpose MLLMs to describe anomalous events across diverse surveillance environments.

\begin{table}[t]
    \centering
    \caption{
    All 504 captions are human-verified. Source categories distinguish unchanged LLM candidates, human-edited descriptions, and manually written captions.}
    \label{tab:caption_provenance}
    \setlength{\tabcolsep}{4pt}
    \small
    \begin{tabular}{lrrrr}
        \toprule
        \textbf{Dataset} & \textbf{Total} & \textbf{Unchanged} & \textbf{Edited} & \textbf{Manual} \\
        \midrule
        Avenue       & 47  & 23 & 9  & 15 \\
        ShanghaiTech & 130 & 87 & 22 & 21 \\
        StreetScene  & 205 & 3  & 10 & 192 \\
        ComplexVAD   & 122 & 8  & 59 & 55 \\
        \midrule
        \textbf{Total} & \textbf{504} & \textbf{121} & \textbf{100} & \textbf{283} \\
        \bottomrule
    \end{tabular}
\end{table}

\subsection{Annotation Structure}
\label{sec:annotation_structure}

\begin{figure}[t]
    \centering
    \includegraphics[width=\columnwidth]{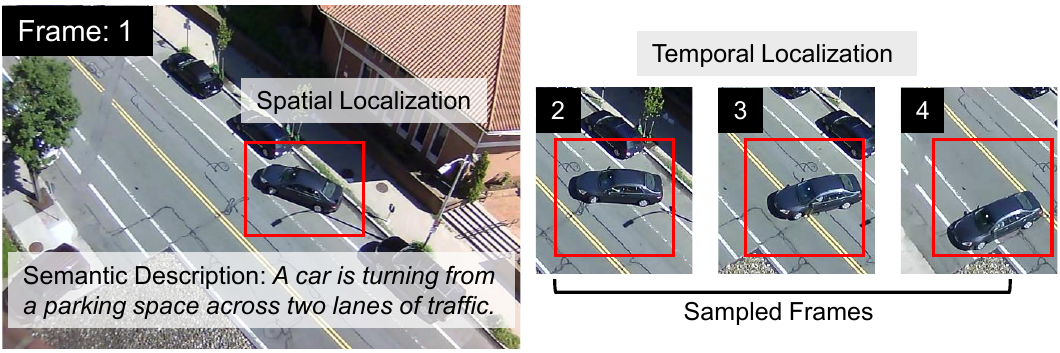}
    \caption{
    A representative StreetScene anomaly illustrating spatial localization through bounding boxes, object tracking across sampled frames, and a human-verified semantic description of the anomalous event.}
    \label{fig:annotation_example}
    \vspace{-5mm}
\end{figure}

SceneVAU-Bench provides a unified annotation structure across all four datasets. Each annotated anomaly includes a natural-language description, temporal boundaries, sampled frames, and associated object tracks. Multiple anomalies within the same video are represented separately, with individual descriptions, temporal intervals, and track references. This representation extends conventional VAD ground truth beyond anomaly labels and temporal intervals, providing semantic and object-level annotations for more comprehensive evaluation. An example annotated object is illustrated in Figure \ref{fig:annotation_example}.

Most existing LLM-based VAD methods primarily produce frame-level anomaly scores and natural-language descriptions, without explicit spatial localization or object tracking outputs. While our evaluation assesses these methods according to their available outputs, the unified benchmark annotations also support future approaches capable of spatially grounded anomaly understanding.

%% file: 4_eval.tex
\section{Evaluation Protocol}
\label{sec:evaluation_protocol}

SceneVAU-Bench evaluates LLM-based VAD methods along three complementary dimensions: (i) anomaly detection and temporal localization, (ii) semantic anomaly understanding, and (iii) anomaly assertion. These dimensions distinguish whether a method detects anomalous activity, correctly describes the underlying event, and appropriately claims abnormality. All methods are evaluated against the same ground-truth annotations, using their available anomaly scores, temporal predictions, and natural-language outputs.

\subsection{Event-Level Caption Alignment}
\label{sec:caption_alignment}

To evaluate semantic understanding, we associate one predicted caption with each ground-truth anomalous event. Let $u=[s_u,e_u]$ denote an annotated event with inclusive frame boundaries, and let $w=[s_w,e_w)$ denote a method's prediction window. We define the window midpoint as $m_w=(s_w+e_w-1)/2$ and identify candidate windows by
\begin{equation}
C(u)=\{w:s_u\leq m_w\leq e_u\}.
\label{eq:caption_candidates}
\end{equation}
If no window satisfies this condition, we instead consider windows containing the midpoint of the ground-truth event.

Among the candidates, we select the window with the highest reported anomaly score, using the original anomaly verdict to break score ties. Missing scores are treated as $-\infty$, missing verdicts as zero, and remaining ties are resolved by input order. This procedure selects one caption per annotated event without using ground-truth caption similarity to determine the selection. It also avoids relying on temporal intersection-over-union (tIoU) for caption matching, which can disadvantage methods producing short fixed-length windows. The selected caption is subsequently compared with the event's human-verified description.

\subsection{Anomaly Detection and Temporal Localization}
\label{sec:detection_localization}

We evaluate frame-level anomaly detection using micro-averaged Area Under the Receiver Operating Characteristic Curve (AUROC) and Average Precision (AP). For each dataset, anomaly scores and binary ground-truth labels are pooled across all test frames. We use the same frame-level ground truth for every method and retain the reported anomaly scores without per-video normalization. AUROC evaluates the ranking of anomalous versus normal frames, while AP measures precision across recall levels.

Temporal localization is evaluated using \textbf{Segment Recall at tIoU $0.5$} (Seg@0.5). Consecutive or overlapping prediction windows with positive anomaly verdicts are merged into predicted anomaly segments, denoted by $\mathcal{S}$. A ground-truth event is successfully localized if at least one predicted segment achieves sufficient temporal overlap:
\begin{equation}
\mathrm{Seg@0.5}
=
\frac{1}{|\mathcal{U}|}
\sum_{u\in\mathcal{U}}
% \mathbb{1}
\ind\!
\left[
\max_{S\in\mathcal{S}}
\mathrm{tIoU}(S,u)\geq 0.5
\right],
\label{eq:segment_recall}
\end{equation}
where $\mathcal{U}$ is the set of annotated anomalous events and $\mathrm{tIoU}(S,u)=|S\cap u|/|S\cup u|$. Unlike frame-level AUROC and AP, Seg@0.5 directly evaluates the temporal alignment of predicted anomaly intervals with annotated events.

\noindent\textbf{Spatial Localization.}
SceneVAU-Bench also provides object-track annotations for anomalous events across all four datasets, enabling evaluation of spatially grounded anomaly detection. Established localization metrics, such as the Region-Based Detection Criterion (RBDC) and Track-Based Detection Criterion (TBDC) \cite{ds_streetscene}, assess the localization of anomalous regions and tracks, respectively. However, none of the evaluated methods provides the corresponding spatial anomaly predictions required by these metrics. Consequently, we do not report RBDC or TBDC scores for the evaluated methods. Nevertheless, the released annotations support future evaluation of methods capable of spatially localizing anomalous objects and events.

\subsection{Semantic Anomaly Understanding}
\label{sec:semantic_evaluation}

We assess whether the selected caption describes the correct anomalous event using one embedding-based metric and three LLM-judge-based metrics.

\noindent\textbf{BERTScore Recall (BERT-R).}
BERT \cite{devlin2019bert} is widely used to assess semantic similarity \cite{mumcu2026agentic, mumcu2025llm, athar2025vicas, ee2025deduce, huidrom2025assessing}. We measure how well predicted captions capture the semantic content of ground-truth descriptions using BERTScore recall \cite{bertscore}. BERTScore compares contextual token representations between predicted and reference captions to assess semantic coverage. We report baseline-rescaled recall rather than precision or F1.

\noindent\textbf{Judge Correctness (Judge-Q).}
Motivated by prior LLM-based evaluation of open-ended responses and video descriptions~\cite{zheng2023judging,maaz2024video}, a text-based LLM judge evaluates the predicted caption against the human-verified reference description and assigns a correctness score from 1 to 5. The rubric considers the core actor, action, objects, and event-defining context, with higher scores indicating more complete and accurate descriptions. The reported Judge-Q is the mean correctness score across annotated events.

\noindent\textbf{Judge Same-Anomaly Agreement (Judge-Same).}
The same judge determines whether the predicted caption identifies the same core anomalous event as the reference. This binary judgment considers the event-defining actor, action, and contextual relationships, rather than requiring identical wording or an explicit statement that the activity is anomalous. Judge-Same is the proportion of annotated events receiving a positive agreement judgment.

\noindent\textbf{Judge Anomaly-Type F1 (Judge-F1).}
We additionally assess whether predictions identify the correct type of anomalous activity. For each dataset, the judge constructs a closed anomaly-type taxonomy from the ground-truth descriptions, following the general approach of LLM-based taxonomy generation~\cite{wan2024tnt}. Ground-truth and predicted captions are then classified separately using this taxonomy. We report macro-averaged F1~\cite{sokolova2009systematic} across anomaly types assigned to ground-truth events, treating each type equally. These categories are automatically derived rather than independently human-annotated.

All three metrics use a text-only LLM judge to compare predicted captions against human-verified references, without accessing video frames, spatial annotations, or detector scores. Thus, they measure reference agreement rather than independent visual correctness.

\subsection{Anomaly Assertion}
\label{sec:anomaly_assertion}

\begin{table}[t]
\centering
\caption{
Each metric group addresses a distinct aspect of anomaly understanding.}
\label{tab:evaluation_dimensions}
\small
\renewcommand{\arraystretch}{0.95}
\begin{tabularx}{\columnwidth}{@{}l@{\hspace{8pt}}X@{}}
\toprule
\textbf{Section} & \textbf{Evaluation Question} \\
\midrule
\ref{sec:detection_localization} &
Can the method detect anomalous activity and accurately localize it in time? \\
\ref{sec:semantic_evaluation} &
Does the description correctly identify the anomalous event? \\
\ref{sec:anomaly_assertion} &
Does the method explicitly recognize anomalous activity without falsely flagging normal behavior? \\
\bottomrule
\end{tabularx}
\vspace{-5mm}
\end{table}

We evaluate whether methods assert anomalous activity, independently of semantic correctness. Let $v_w\in\{0,1\}$ denote the anomaly verdict for window $w$, extracted using fixed method-specific rules without LLM-judge reassessment (see supplementary material).

\noindent\textbf{Anomaly Assertion Recall (Assert).}
The fraction of annotated events with at least one positive verdict:
\begin{equation}
\mathrm{Assert}
=
\frac{1}{|\mathcal{U}|}
\sum_{u\in\mathcal{U}}
\ind\!\left[
\exists\, w\in C(u): v_w=1
\right],
\label{eq:anomaly_named}
\end{equation}
where $\mathcal{U}$ denotes the annotated events and $C(u)$ is the candidate-window set defined in Sec.~\ref{sec:caption_alignment}. Unlike semantic evaluation, Assert considers all candidate windows and does not require identification of the correct event.

\noindent\textbf{False Anomaly Claim Rate (False).}
The fraction of normal prediction windows with positive verdicts:
\begin{equation}
\mathrm{False}
=
\frac{1}{|\mathcal{N}|}
\sum_{w\in\mathcal{N}} v_w,
\label{eq:false_claims}
\end{equation}
where $\mathcal{N}$ contains windows with no overlap with annotated anomalies. Assert is event-averaged, whereas False is window-averaged; higher Assert and lower False are desirable.
%sec:detection_localization
%sec:semantic_evaluation
Together with detection and localization (Sec.~\ref{sec:detection_localization}) and semantic understanding (Sec.~\ref{sec:semantic_evaluation}), anomaly assertion provides a complementary evaluation dimension. As summarized in Table~\ref{tab:evaluation_dimensions}, these three metric groups address distinct questions about a method's ability to detect, describe, and explicitly recognize anomalous activity.

%\subsection{Aggregation and Additional Metrics}
%\label{sec:additional_metrics}

%All metrics are reported separately for Avenue, ShanghaiTech, StreetScene, and ComplexVAD. Frame-level AUROC and AP are computed over pooled test frames within each dataset; event-level metrics are averaged over annotated events, while False is averaged over eligible normal windows. Judge-F1 is macro-averaged across reference-derived anomaly types. Unavailable metrics are reported as dashes rather than zeros.

%Our semantic evaluation is conditioned on annotated event intervals for caption selection and should therefore be distinguished from end-to-end anomaly discovery. Although SceneVAU-Bench provides object-track references, most evaluated methods do not produce corresponding spatial localization outputs, so quantitative object-level localization is outside the present comparison.

%Additional completed metrics, including BLEU-4, METEOR, ROUGE-L, CIDEr-D, BERTScore-F1, BERT sentence similarity, Judge Type Accuracy, actor/action/object/location agreement, Segment Recall at tIoU thresholds $0.3$ and $0.7$, Pointing Accuracy, verdict--score agreement (VSA), Distinct-2, and caption-length statistics, are presented in the supplementary material.

\subsection{Aggregation and Additional Metrics}
\label{sec:additional_metrics}

Results are reported separately for each dataset. AUROC and AP are computed over pooled test frames, event-level metrics over annotated events, and False over normal windows. Judge-F1 is macro-averaged across reference-derived anomaly types. Unavailable metrics are marked with dashes.

Semantic evaluation uses ground-truth event intervals for caption selection and does not measure end-to-end anomaly discovery. Although object-track annotations are available, compatible spatial predictions are not provided by the evaluated methods, precluding quantitative object-level localization.

Additional metrics are provided in the supplementary material, including lexical and semantic caption similarity, anomaly-type accuracy, judge component agreement, temporal localization at additional thresholds, pointing accuracy, verdict--score agreement, caption diversity, and length statistics.

%% file: 5_sceneVAU.tex
\section{SceneVAU-Bench}
\label{sec:scenevau_results}

We evaluate 15 configurations spanning recent LLM- and MLLM-based video anomaly detection approaches \cite{lavad,vera,eventvad,flashback,qvad,holmesvau,li2026vadtree,latern,corevad,csivad,anomalyruler} and zero-shot MLLM baselines \cite{qwen35,llavavideo,gemma4}. Most of these approaches have primarily been evaluated on multi-scene benchmarks such as UCF-Crime \cite{sultani2018real,mumcu2026video}, where anomalies often correspond to recognizable action categories. In contrast, SceneVAU-Bench evaluates their ability to detect and understand scene-specific anomalies across Avenue \cite{semisup_lu2013abnormal}, ShanghaiTech \cite{ds_shangai}, StreetScene \cite{ds_streetscene}, and ComplexVAD \cite{mumcu2025complexvad}, comprising 504 human-verified anomalous events. All methods are evaluated using the unified protocol described in Sec.~\ref{sec:evaluation_protocol}. Semantic correctness is assessed against the human-verified descriptions using a text-only LLM judge (\texttt{qwen3.8-27b}) with temperature zero and a fixed evaluation rubric. Table~\ref{tab:main_results} presents the dataset-specific results across our three evaluation dimensions. Additional implementation details, method configurations, evaluation settings, and judge prompts are provided in the supplementary material.

\input{main_table}

\subsection{Overall Benchmark Performance}
\label{sec:overall_performance}

No single method consistently achieves the best performance across all evaluation dimensions. QVAD achieves the highest frame-level AUROC on Avenue (0.763) and ComplexVAD (0.714), while AnomalyRuler with the OpenAI API leads on ShanghaiTech (0.847), and LAVAD performs best on StreetScene (0.592). Temporal localization remains challenging across all datasets, with the highest Seg@0.5 reaching only 0.300 on ShanghaiTech, indicating substantial room for improvement in identifying accurate anomaly boundaries.

Semantic understanding reveals similarly limited performance. QVAD achieves the highest Judge-Q and Judge-Same scores on StreetScene (2.059 and 0.263) and ComplexVAD (2.533 and 0.426), while VADTree and LATERN achieve the highest Judge-Q on Avenue (3.128) and ShanghaiTech (3.069), respectively. Nevertheless, even the strongest methods frequently fail to identify the correct anomalous event. The best Judge-Same agreement ranges from 0.263 on StreetScene to 0.681 on Avenue. Interestingly, zero-shot Qwen3.5 achieves the highest BERTScore recall on three datasets, despite not leading the corresponding judge-based correctness metrics. These findings highlight the importance of evaluating multiple complementary dimensions rather than relying on a single detection or semantic similarity metric.

\subsection{Detection vs. Semantic Understanding}
\label{sec:detection_vs_understanding}

\begin{figure}[t]
    \centering
    \includegraphics[width=\columnwidth]{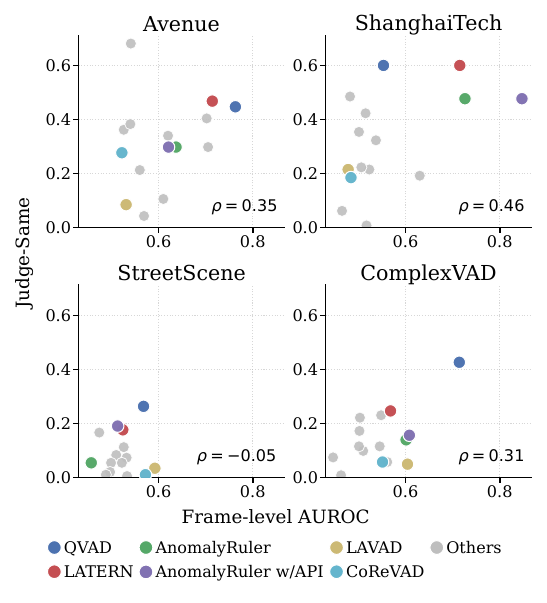}
    \caption{
    Frame-level AUROC versus Judge-Same agreement
    across four datasets. Each point represents one
    evaluated configuration. Spearman's rank correlation
    ($\rho$) is reported for each dataset.}
    \label{fig:detection_semantic_gap}
    \vspace{-7mm}
\end{figure}

Conventional anomaly detection performance does not necessarily translate into accurate semantic understanding. On ShanghaiTech, AnomalyRuler with the OpenAI API achieves the highest AUROC (0.847) and AP (0.829), yet its Judge-Q score (2.377) remains below that of LATERN (3.069). Similarly, LAVAD achieves the highest AUROC (0.592) and AP (0.421) on StreetScene, but identifies the correct anomalous event in only 3.4\% of cases according to Judge-Same. In comparison, QVAD obtains a slightly lower AUROC (0.568) but substantially higher Judge-Same agreement (26.3\%). These discrepancies demonstrate that accurately distinguishing anomalous frames from normal ones does not guarantee correct identification of the underlying anomalous activity. Figure~\ref{fig:detection_semantic_gap} further illustrates this relationship across the evaluated methods and datasets.

A similar distinction emerges between semantic similarity and event-level correctness. On StreetScene, CoReVAD achieves the highest BERTScore recall (0.509), yet its Judge-Same agreement is only 1.0\%. On ComplexVAD, zero-shot Qwen3.5 leads in BERTScore recall (0.448), while QVAD achieves considerably higher Judge-Same agreement (0.426 versus 0.172) despite lower BERTScore recall (0.327). These results indicate that semantic coverage of a reference description does not necessarily establish whether the correct anomaly has been identified. Taken together, the findings motivate evaluating detection accuracy, caption similarity, and anomaly-specific semantic correctness as distinct but complementary objectives.

\subsection{Scene-Specific Challenges}
\label{sec:scene_specific_challenges}

The results reveal substantial differences in semantic understanding across datasets. On Avenue, VADTree achieves a Judge-Same agreement of 0.681, while QVAD and LATERN both reach 0.600 on ShanghaiTech. In contrast, StreetScene presents considerably greater difficulty, with the highest Judge-Same agreement reaching only 0.263 (QVAD) and the best detection AUROC remaining below 0.600. StreetScene contains context-dependent anomalies, such as pedestrians crossing outside designated areas or cyclists violating spatial restrictions \cite{ds_streetscene}. Recognizing these activities alone is insufficient to establish their abnormality without considering the surrounding scene.

\begin{figure}[t]
    \centering
    \includegraphics[width=\columnwidth]{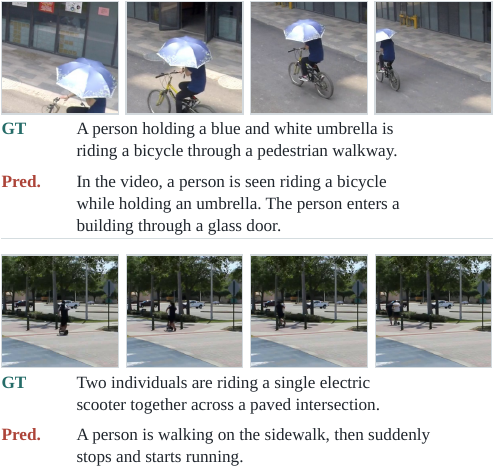}
    \caption{{Qualitative failures in scene-specific anomaly understanding.}
    \textit{Top (ShanghaiTech, EventVAD):} The model correctly describes a person riding a bicycle while holding an umbrella but fails to recognize the activity as anomalous in the scene context.
    \textit{Bottom (ComplexVAD, LLaVA-Video):} The model incorrectly describes a person stopping and running instead of the anomalous interaction involving two individuals riding a single electric scooter.
    GT denotes the human-verified anomaly description, and Pred.\ denotes the model-generated description.}
    \label{fig:qualitative_failures}
    \vspace{-6mm}

\end{figure}

ComplexVAD introduces additional challenges through anomalies involving interactions between people and objects \cite{mumcu2025complexvad}. Although QVAD achieves the highest detection AUROC (0.714), its Judge-Same agreement reaches only 0.426, with all other methods achieving at most 0.246. This suggests that detecting anomalous activity is not sufficient to reliably identify the interactions responsible for the event. Qualitative examples of scene-specific failures are illustrated in Fig.~\ref{fig:qualitative_failures}. Overall, these findings highlight the difficulty of scene-specific anomaly understanding, particularly when abnormality depends on spatial context or interactions rather than the presence of a recognizable action.

\subsection{Benchmark Website and Global Results}
\label{sec:benchmark_website}

To support reproducibility and future research, SceneVAU-Bench will be made publicly available through a dedicated benchmark website following the completion of the double-blind peer-review process. The platform will provide access to the unified ground-truth annotations, including human-verified anomaly descriptions, temporal intervals, and associated object tracks, together with evaluation code and detailed metric definitions. It will also present the evaluated methods' results across all four datasets, enabling comparisons across anomaly detection, semantic understanding, and anomaly assertion.

In addition to dataset-specific results, the website will provide global rankings based on equally weighted averages across the four datasets, with each evaluation metric reported separately. A public leaderboard and standardized evaluation interface are also planned to facilitate future submissions and comparisons under a consistent protocol. These resources aim to support the development of methods that move beyond conventional anomaly detection toward more accurate, scene-aware, and spatially grounded video anomaly understanding.

%% file: main_table.tex
% ---------------------------------------------------------------------------
% SceneVAU-Bench main results (4 datasets x 15 methods, 9 metrics)
% Preamble requirements:
%   \usepackage{booktabs,multirow,array,graphicx}
%   \usepackage[table]{xcolor}   % load BEFORE cvpr.sty if you get an option clash
% ---------------------------------------------------------------------------
\definecolor{bestbg}{HTML}{E3ECF9}   % soft tint behind best-in-column
\definecolor{subtle}{HTML}{6B7280}   % secondary text (event counts, arrows, dashes)
\definecolor{hair}{HTML}{C5CBD3}     % hairline between datasets
\newcommand{\bst}[1]{\cellcolor{bestbg}\textbf{#1}}
\newcommand{\na}{{\color{subtle}--}}
\newcommand{\hdr}[1]{\textbf{\fontsize{7.5}{8.5}\selectfont #1}}
\newcommand{\ua}{{\color{subtle}\scriptsize$\uparrow$}}
\newcommand{\da}{{\color{subtle}\scriptsize$\downarrow$}}
\newcolumntype{M}{>{\hbox to 1.50cm\bgroup\hss}c<{\hss\egroup}}   % equal-width, centered metric columns

\begin{table*}[p]
\centering
\caption{{Dataset-specific anomaly detection, semantic understanding, and anomaly assertion on SceneVAU-Bench.} AUROC/AP: frame-level detection; Seg@0.5: temporal segment recall; BERT-R: BERTScore recall. Judge-Q (1--5), Judge-Same, and Judge-F1 (anomaly-type macro-F1) use the LLM judge. Assert/False measure anomaly assertion/false-claim rate. \textbf{Bold}: best per dataset and metric; dashes: unavailable.}
\label{tab:main_results}
%\vspace{2pt}
\begingroup
\fontsize{8}{9.2}\selectfont
\renewcommand{\arraystretch}{1.0}\setlength{\tabcolsep}{1.2pt}
\setlength{\aboverulesep}{0.5ex}\setlength{\belowrulesep}{0.5ex}
\begin{tabular*}{\textwidth}{@{}l @{\hspace{8pt}} l @{\extracolsep{\fill}}
    MMM @{\hspace{5pt}} MMMM @{\hspace{5pt}} MM @{}}
\toprule
& & \multicolumn{3}{c}{\textbf{Detection \& Localization}}
  & \multicolumn{4}{c}{\textbf{Semantic Understanding}}
  & \multicolumn{2}{c}{\textbf{Anomaly Assertion}} \\
\cmidrule(lr){3-5}\cmidrule(lr){6-9}\cmidrule(l){10-11}
& \textbf{Method}
& \hdr{AUROC}\ua & \hdr{AP}\ua & \hdr{Seg@0.5}\ua
& \hdr{BERT-R}\ua & \hdr{Judge-Q}\ua & \hdr{Judge-Same}\ua & \hdr{Judge-F1}\ua
& \hdr{Assert}\ua & \hdr{False}\da \\
\midrule
\multirow{15}{*}{\rotatebox[origin=c]{90}{\textbf{Avenue}\enspace{\scriptsize\color{subtle}47 events}}} & QVAD & \bst{0.763} & 0.534 & 0.128 & 0.302 & 2.660 & 0.447 & 0.220 & 0.596 & 0.039 \\
 & LATERN & 0.714 & \bst{0.592} & \bst{0.255} & 0.509 & 2.681 & 0.468 & 0.345 & \bst{0.915} & 0.625 \\
 & VADTree & 0.541 & 0.285 & \na & 0.336 & \bst{3.128} & \bst{0.681} & 0.373 & \na & \na \\
 & ZS Qwen3.5 & 0.620 & 0.341 & 0.106 & \bst{0.523} & 2.340 & 0.340 & 0.265 & 0.298 & \bst{0.000} \\
 & ZS LLaVA-Video & 0.526 & 0.271 & 0.000 & 0.463 & 2.191 & 0.362 & 0.286 & 0.021 & \bst{0.000} \\
 & AnomalyRuler & 0.637 & 0.335 & 0.106 & 0.254 & 2.128 & 0.298 & 0.258 & 0.660 & 0.130 \\
 & \hspace{0.9em}{\color{subtle}w/API} & 0.621 & 0.452 & 0.064 & 0.125 & 1.723 & 0.298 & 0.233 & 0.872 & 0.146 \\
 & CSI-VAD & 0.702 & 0.433 & 0.043 & 0.278 & 2.234 & 0.404 & 0.406 & 0.872 & 0.432 \\
 & EventVAD & 0.540 & 0.265 & 0.000 & 0.320 & 2.298 & 0.383 & \bst{0.411} & 0.064 & \bst{0.000} \\
 & Flashback & 0.705 & 0.496 & 0.149 & 0.237 & 2.085 & 0.298 & 0.306 & 0.383 & 0.010 \\
 & ZS Gemma-4 & 0.560 & 0.286 & 0.149 & 0.426 & 1.872 & 0.213 & 0.158 & 0.277 & 0.013 \\
 & CoReVAD & 0.522 & 0.307 & 0.085 & 0.456 & 1.915 & 0.277 & 0.303 & 0.277 & 0.035 \\
 & LAVAD & 0.531 & 0.255 & \na & 0.373 & 1.404 & 0.085 & 0.102 & \na & \na \\
 & Holmes-VAU & 0.569 & 0.360 & 0.000 & 0.309 & 1.277 & 0.043 & 0.067 & 0.000 & \bst{0.000} \\
 & VERA & 0.610 & 0.321 & 0.064 & 0.247 & 1.340 & 0.106 & 0.057 & 0.426 & 0.090 \\
\addlinespace[1.5pt]\arrayrulecolor{hair}\cmidrule(l){2-11}\arrayrulecolor{black}\addlinespace[1.5pt]
\multirow{15}{*}{\rotatebox[origin=c]{90}{\textbf{ShanghaiTech}\enspace{\scriptsize\color{subtle}130 events}}} & QVAD & 0.553 & 0.483 & 0.062 & 0.299 & 3.062 & \bst{0.600} & \bst{0.482} & 0.569 & 0.027 \\
 & LATERN & 0.715 & 0.671 & 0.215 & 0.474 & \bst{3.069} & \bst{0.600} & 0.424 & 0.908 & 0.466 \\
 & VADTree & 0.482 & 0.431 & \na & 0.288 & 2.585 & 0.485 & 0.363 & \na & \na \\
 & ZS Qwen3.5 & 0.515 & 0.434 & 0.062 & \bst{0.485} & 2.408 & 0.423 & 0.468 & 0.138 & \bst{0.000} \\
 & ZS LLaVA-Video & 0.501 & 0.426 & 0.023 & 0.437 & 2.238 & 0.354 & 0.361 & 0.038 & 0.006 \\
 & AnomalyRuler & 0.726 & 0.660 & \bst{0.300} & 0.221 & 2.638 & 0.477 & 0.279 & 0.815 & 0.085 \\
 & \hspace{0.9em}{\color{subtle}w/API} & \bst{0.847} & \bst{0.829} & 0.231 & 0.152 & 2.377 & 0.477 & 0.364 & \bst{0.954} & 0.061 \\
 & CSI-VAD & 0.523 & 0.446 & 0.038 & 0.221 & 1.685 & 0.215 & 0.298 & 0.485 & 0.341 \\
 & EventVAD & 0.537 & 0.448 & 0.000 & 0.306 & 2.100 & 0.323 & 0.270 & 0.015 & \bst{0.000} \\
 & Flashback & 0.630 & 0.570 & 0.069 & 0.276 & 1.731 & 0.192 & 0.198 & 0.192 & 0.005 \\
 & ZS Gemma-4 & 0.506 & 0.428 & 0.046 & 0.444 & 1.846 & 0.223 & 0.215 & 0.085 & 0.013 \\
 & CoReVAD & 0.484 & 0.448 & 0.100 & 0.452 & 1.677 & 0.185 & 0.141 & 0.223 & 0.022 \\
 & LAVAD & 0.478 & 0.406 & \na & 0.377 & 1.754 & 0.215 & 0.158 & \na & \na \\
 & Holmes-VAU & 0.465 & 0.392 & 0.015 & 0.264 & 1.346 & 0.062 & 0.043 & 0.038 & \bst{0.000} \\
 & VERA & 0.517 & 0.491 & 0.038 & 0.150 & 1.023 & 0.008 & 0.016 & 0.269 & 0.079 \\
\addlinespace[1.5pt]\arrayrulecolor{hair}\cmidrule(l){2-11}\arrayrulecolor{black}\addlinespace[1.5pt]
\multirow{15}{*}{\rotatebox[origin=c]{90}{\textbf{StreetScene}\enspace{\scriptsize\color{subtle}205 events}}} & QVAD & 0.568 & 0.328 & 0.141 & 0.272 & \bst{2.059} & \bst{0.263} & \bst{0.180} & 0.380 & 0.078 \\
 & LATERN & 0.524 & 0.346 & \bst{0.229} & 0.464 & 1.678 & 0.176 & 0.082 & 0.873 & 0.373 \\
 & VADTree & 0.526 & 0.322 & \na & 0.222 & 1.537 & 0.112 & 0.033 & \na & \na \\
 & ZS Qwen3.5 & 0.510 & 0.310 & 0.029 & 0.489 & 1.527 & 0.083 & 0.075 & 0.146 & 0.006 \\
 & ZS LLaVA-Video & 0.499 & 0.300 & 0.000 & 0.448 & 1.444 & 0.054 & 0.060 & 0.063 & 0.015 \\
 & AnomalyRuler & 0.457 & 0.284 & 0.088 & 0.248 & 1.302 & 0.054 & 0.048 & 0.639 & 0.123 \\
 & \hspace{0.9em}{\color{subtle}w/API} & 0.513 & 0.299 & 0.083 & 0.231 & 1.688 & 0.190 & 0.048 & 0.610 & 0.131 \\
 & CSI-VAD & 0.474 & 0.295 & 0.122 & 0.314 & 1.624 & 0.166 & 0.051 & \bst{0.946} & 0.715 \\
 & EventVAD & 0.532 & 0.316 & 0.000 & 0.316 & 1.473 & 0.073 & 0.043 & 0.000 & \bst{0.000} \\
 & Flashback & 0.522 & 0.319 & 0.000 & 0.327 & 1.332 & 0.054 & 0.032 & 0.039 & 0.001 \\
 & ZS Gemma-4 & 0.497 & 0.300 & 0.005 & 0.365 & 1.185 & 0.020 & 0.018 & 0.093 & 0.020 \\
 & CoReVAD & 0.572 & 0.317 & 0.005 & \bst{0.509} & 1.224 & 0.010 & 0.036 & 0.161 & 0.052 \\
 & LAVAD & \bst{0.592} & \bst{0.421} & \na & 0.396 & 1.278 & 0.034 & 0.035 & \na & \na \\
 & Holmes-VAU & 0.533 & 0.324 & 0.000 & 0.249 & 1.024 & 0.005 & 0.003 & 0.010 & \bst{0.000} \\
 & VERA & 0.488 & 0.282 & 0.000 & 0.163 & 1.063 & 0.010 & 0.008 & 0.151 & 0.032 \\
\addlinespace[1.5pt]\arrayrulecolor{hair}\cmidrule(l){2-11}\arrayrulecolor{black}\addlinespace[1.5pt]
\multirow{15}{*}{\rotatebox[origin=c]{90}{\textbf{ComplexVAD}\enspace{\scriptsize\color{subtle}122 events}}} & QVAD & \bst{0.714} & \bst{0.421} & 0.041 & 0.327 & \bst{2.533} & \bst{0.426} & \bst{0.295} & 0.320 & 0.006 \\
 & LATERN & 0.568 & 0.220 & 0.066 & 0.425 & 1.951 & 0.246 & 0.200 & \bst{0.975} & 0.524 \\
 & VADTree & 0.446 & 0.152 & \na & 0.206 & 1.361 & 0.074 & 0.063 & \na & \na \\
 & ZS Qwen3.5 & 0.502 & 0.176 & 0.025 & \bst{0.448} & 1.820 & 0.172 & 0.185 & 0.148 & 0.004 \\
 & ZS LLaVA-Video & 0.503 & 0.177 & 0.025 & 0.419 & 1.844 & 0.221 & 0.211 & 0.131 & 0.004 \\
 & AnomalyRuler & 0.601 & 0.327 & \bst{0.221} & 0.210 & 1.582 & 0.139 & 0.125 & 0.951 & 0.141 \\
 & \hspace{0.9em}{\color{subtle}w/API} & 0.608 & 0.259 & 0.205 & 0.180 & 1.623 & 0.156 & 0.115 & 0.770 & 0.060 \\
 & CSI-VAD & 0.548 & 0.207 & 0.123 & 0.273 & 1.820 & 0.230 & 0.232 & 0.852 & 0.371 \\
 & EventVAD & 0.561 & 0.197 & 0.000 & 0.323 & 1.402 & 0.057 & 0.084 & 0.016 & 0.002 \\
 & Flashback & 0.510 & 0.187 & 0.008 & 0.251 & 1.475 & 0.098 & 0.145 & 0.148 & 0.001 \\
 & ZS Gemma-4 & 0.501 & 0.175 & 0.000 & 0.386 & 1.582 & 0.115 & 0.102 & 0.139 & 0.008 \\
 & CoReVAD & 0.551 & 0.213 & 0.041 & 0.423 & 1.393 & 0.057 & 0.081 & 0.213 & 0.004 \\
 & LAVAD & 0.604 & 0.238 & \na & 0.345 & 1.361 & 0.049 & 0.042 & \na & \na \\
 & Holmes-VAU & 0.463 & 0.154 & 0.008 & 0.232 & 1.131 & 0.008 & 0.015 & 0.008 & \bst{0.000} \\
 & VERA & 0.545 & 0.201 & 0.090 & 0.214 & 1.320 & 0.115 & 0.048 & 0.582 & 0.055 \\
\bottomrule
\end{tabular*}
\endgroup
\end{table*}

%% file: 6_end.tex
\section{Limitations and Future Directions}
\label{sec:limitations}

SceneVAU-Bench provides a unified evaluation of scene-specific anomaly understanding across four established single-scene datasets, although its current evaluation is constrained by the capabilities of existing methods. Most recent LLM- and MLLM-based VAD approaches have primarily been developed and evaluated on weakly supervised, multi-scene benchmarks and typically provide frame-level anomaly scores and semantic descriptions, rather than explicit spatial localization or object tracking. Consequently, although SceneVAU-Bench includes object-track annotations, the evaluated methods do not support quantitative spatial localization metrics such as RBDC and TBDC. Future work can extend the benchmark evaluation to methods that jointly perform semantic understanding, temporal detection, spatial localization, and object tracking.

The results also highlight challenges in balancing anomaly detection and false alarms. For example, LATERN achieves high anomaly-assertion recall across datasets but also produces frequent false claims on normal windows, while CSI-VAD reaches 0.946 assertion recall on StreetScene with a false-claim rate of 0.715. These findings emphasize the importance of developing methods that recognize scene-specific anomalies without broadly labeling normal activities as anomalous. Future approaches should explicitly incorporate scene context and spatial relationships to improve both anomaly identification and the reliability of anomaly assertions.

Finally, semantic evaluation currently selects representative captions using ground-truth event intervals, enabling comparisons across methods with different temporal resolutions but not constituting fully end-to-end anomaly understanding. The LLM-based correctness metrics also rely on automated judgments, with Judge-F1 using automatically derived anomaly-type categories. Future extensions may incorporate independent human validation, additional scene-specific datasets, and end-to-end evaluation protocols that jointly assess anomaly discovery, localization, tracking, and explanation.

\section{Conclusion}
\label{sec:conclusion}

We introduced SceneVAU-Bench, a benchmark for evaluating scene-specific and grounded video anomaly understanding. By enriching four established single-scene VAD datasets with 504 human-verified anomaly descriptions and associated temporal and object-track annotations, SceneVAU-Bench enables evaluation beyond conventional anomaly detection. Our unified protocol assesses detection accuracy, temporal localization, semantic correctness, and anomaly assertion across 15 configurations of recent LLM- and MLLM-based approaches. The results reveal substantial gaps between detecting anomalous frames, identifying the correct anomalous events, and accurately localizing them in time, particularly for context-dependent activities and object interactions. These findings highlight the need for methods that reason about scene-specific normality rather than relying primarily on recognizable anomaly categories. Following the double-blind peer-review process, we will publicly release the benchmark annotations, evaluation tools, and results to support future research toward more reliable and spatially grounded video anomaly understanding.

%% file: X_suppl.tex
\clearpage

% SceneVAU-Bench supplementary material: Section A
% Requires \usepackage{booktabs}; main CVPR template provides graphicx.

\section{Dataset and Annotation Details}
\label{app:dataset_annotations}

\subsection{Dataset Inventory}
\label{app:dataset_inventory}

SceneVAU-Bench extends four established single-scene video anomaly detection datasets: Avenue~\cite{semisup_lu2013abnormal}, ShanghaiTech~\cite{ds_shangai}, StreetScene~\cite{ds_streetscene}, and ComplexVAD~\cite{mumcu2025complexvad}. The benchmark contains 504 human-verified anomalous-event descriptions. Table~\ref{tab:supp_dataset_inventory} summarizes the evaluation split and the captioned-event inventory. The number of captioned events is distinct from both the number of videos and the number of anomalous frames. In particular, a video may contain multiple separately annotated events. For example, ComplexVAD video \texttt{4199} contains two distinct skateboard-fall events, each with its own temporal interval, sampled-frame references, and object-track associations.

\begin{table}[t]
\centering
\caption{\textbf{Dataset inventory.} Test frames and anomalous-frame percentages use the shared frame-level evaluation ground truth. Events denote human-verified, captioned anomaly events.}
\label{tab:supp_dataset_inventory}
\scriptsize
\setlength{\tabcolsep}{3.2pt}
\begin{tabular}{@{}lrrrr@{}}
\toprule
\textbf{Dataset} & \textbf{Videos} & \textbf{Frames} & \textbf{Anom. (\%)} & \textbf{Events} \\
\midrule
Avenue & 21 & 15,324 & 24.2 & 47 \\
ShanghaiTech & 107 & 40,791 & 42.5 & 130 \\
StreetScene & 35 & 146,410 & 30.1 & 205 \\
ComplexVAD & 113 & 1,609,020 & 17.5 & 122 \\
\midrule
\textbf{Total} & \textbf{276} & \textbf{1,811,545} & -- & \textbf{504} \\
\bottomrule
\end{tabular}
\end{table}

\subsection{Annotation Representation and Grounding}
\label{app:annotation_representation}

Each benchmark event is associated with a final natural-language anomaly description and temporal information identifying its occurrence. The annotation representation additionally links sampled visual evidence and the objects or tracks associated with the event. Multiple anomalies in a video remain separate records rather than being merged on the basis of similar captions. Event intervals use inclusive frame endpoints; the half-open prediction windows produced by evaluated methods are handled separately in Sec.~\ref{app:evaluation_protocol}.

The original dataset records retain some dataset-specific fields. Avenue and ShanghaiTech store clip identifiers, frame boundaries, and sampled visual evidence. StreetScene records identify the annotated track, its class and temporal extent, sampled frame stems, and, where recorded, the initial candidate captions. ComplexVAD records include anomaly and caption-evidence intervals, sampled frames, and object-track IDs with object types and frame ranges. Spatial evidence is linked to the relevant source annotations, including bounding boxes or masks where available. In particular, a track ID and its temporal range in a caption JSON file should not be interpreted as a complete series of per-frame bounding-box coordinates. The benchmark's unified representation retains these event-to-object associations while preserving the underlying dataset-specific annotation sources.

\subsection{Caption Generation and Human Verification}
\label{app:caption_curation}

Candidate anomaly descriptions were obtained using two multimodal language models, Gemma and Qwen. Every final event caption was individually reviewed against the corresponding visual evidence. When an original candidate adequately described the event, it could be retained unchanged. Otherwise, the description was edited to correct, clarify, or consolidate its content, or manually written when neither candidate adequately identified the anomalous event. The final captions are therefore human-verified annotations rather than unreviewed model outputs.

We distinguish three provenance categories: \emph{LLM unchanged}, for a retained candidate description; \emph{human edited}, for a candidate whose underlying event is retained but whose wording or details are revised; and \emph{manually written}, when a substantially different description is required. The source-model attribution is tracked separately from this three-way classification. A \emph{mixed edit} is still counted as human edited, not as an additional annotation category.

\subsection{Detailed Annotation Provenance}
\label{app:annotation_provenance}

Table~\ref{tab:supp_provenance_models} provides the model-specific breakdown underlying the aggregate provenance reported in the main paper. Across 504 events, 121 captions (24.0\%) were accepted unchanged, 100 (19.8\%) were human edited, and 283 (56.2\%) were manually written. The degree of intervention varies substantially across datasets: 93.7\% of StreetScene captions were manually written, compared with 16.2\% for ShanghaiTech. This is a descriptive property of the annotation process, not a controlled measure of dataset difficulty.

\begin{table*}[t]
\centering
\caption{\textbf{Detailed caption provenance for all 504 human-verified events.} Columns separate the originating candidate model and whether its text was retained or edited. Mixed denotes edited captions not reliably attributable to only one candidate. All values are event counts; the three broad categories are unchanged (G+Q), edited (G+Q+Mixed), and manually written.}
\label{tab:supp_provenance_models}
\footnotesize
\setlength{\tabcolsep}{6pt}
\begin{tabular}{@{}lrrrrrrr@{}}
\toprule
& \multicolumn{2}{c}{\textbf{Unchanged}} & \multicolumn{3}{c}{\textbf{Human edited}} & \textbf{Manual} & \textbf{Total} \\
\cmidrule(lr){2-3}\cmidrule(lr){4-6}
\textbf{Dataset} & \textbf{Gemma} & \textbf{Qwen} & \textbf{Gemma} & \textbf{Qwen} & \textbf{Mixed} & \textbf{written} & \textbf{events} \\
\midrule
Avenue & 23 & 0 & 7 & 1 & 1 & 15 & 47 \\
ShanghaiTech & 86 & 1 & 13 & 6 & 3 & 21 & 130 \\
StreetScene & 3 & 0 & 8 & 2 & 0 & 192 & 205 \\
ComplexVAD & 5 & 3 & 23 & 36 & 0 & 55 & 122 \\
\midrule
\textbf{Total} & \textbf{117} & \textbf{4} & \textbf{51} & \textbf{45} & \textbf{4} & \textbf{283} & \textbf{504} \\
\bottomrule
\end{tabular}
\end{table*}

Provenance metadata combines recorded source selections with assignments inferred by comparing final captions to the archived candidate texts. For Avenue and ShanghaiTech, candidate comparison was used to classify captions and attribute sources, including 19 unchanged captions that match candidate text from a different window of the same video (10 Avenue and 9 ShanghaiTech). For six Avenue captions, candidate text was unavailable; their manual-source assignment is inferred rather than established by an original editing log. StreetScene and ComplexVAD use available recorded source fields, supplemented by candidate comparisons for previously unlabeled records. These qualifications concern the reconstruction of caption provenance; all 504 final descriptions underwent human review.

\subsection{Additional Annotation Examples}
\label{app:additional_annotation_examples}

Additional human-verified annotation examples are shown in Fig.~\ref{fig:supp_annotation_gallery} in Sec.~\ref{app:qualitative_examples}. The examples include location-dependent violations and object interactions, using source spatial overlays only where such annotations are available. Table~\ref{tab:supp_caption_revision_examples} contrasts the original candidate texts with unchanged, edited, and manually written final captions.

% SceneVAU-Bench supplementary material: Section B
% Requires \usepackage{booktabs}; uses the same bibliography keys as Pasted text(2).txt.
% Intended to follow scenevau_supplement_A.tex in the CVPR supplementary manuscript.

\section{Evaluated Methods and Implementation Details}
\label{app:methods_implementation}

\subsection{Evaluated Methods}
\label{app:evaluated_methods}

We evaluate 15 caption-producing VAD configurations: 11 previously proposed methods, with AnomalyRuler evaluated in two variants (12 configurations), and three zero-shot vision-language model (VLM) baselines implemented for this benchmark. All configurations are evaluated without training or fine-tuning on the four benchmark test sets, and none receives our ground-truth event captions. This describes the \emph{zero-shot evaluation setting}, rather than implying that the underlying pretrained checkpoints or component models were trained without supervision. Table~\ref{tab:supp_evaluated_methods} summarizes the actual pipelines used in our experiments; these are not necessarily identical to every component of the respective original implementations.

\begin{table*}[t]
\centering
\caption{\textbf{Evaluated methods and the configurations used in SceneVAU-Bench.} We distinguish original components from substitutions or adaptations made in our evaluation. The caption unit is the unit at which each system emits descriptive text; precise window sizes and counts are reported in Table~\ref{tab:supp_window_coverage}.}
\label{tab:supp_evaluated_methods}
\footnotesize
\setlength{\tabcolsep}{4pt}
\renewcommand{\arraystretch}{1.10}
\begin{tabular}{@{}p{0.175\textwidth}p{0.610\textwidth}p{0.140\textwidth}@{}}
\toprule
\textbf{Method} & \textbf{Pipeline in our evaluation} & \textbf{Caption unit} \\
\midrule
AnomalyRuler~\cite{anomalyruler} & One \textbf{Qwen3-VL-8B-Instruct} backbone for rule induction and deduction, replacing the original CogVLM/GPT-4/Mistral stack. & Described frames \\
AnomalyRuler (OpenAI API)~\cite{anomalyruler} & Original \textbf{CogVLM} descriptions, \textbf{GPT-4o} rule induction, and \textbf{Mistral} deduction. Anomaly score is the exponentially weighted mean (span 10) of per-frame verdicts. & Described frames \\
CoReVAD~\cite{corevad} & \textbf{InternVL2-8B}, $448\!\times\!448$ input, structured binary verdict and action description; LRC cleaning and similarity-weighted refinement. Ported from released code and parity-tested against it. & 30-frame windows \\
CSI-VAD~\cite{csivad} & Environment, object, and temporal branches; \textbf{Qwen3-VL-8B-Instruct} in both LVLM and LLM roles; \textbf{RT-DETR} and greedy IoU tracking for the object branch (in place of Qwen2.5-VL-7B / Qwen2.5-7B and RF-DETR Medium / StrongSORT in the original paper). Branch scores are averaged. Code was unavailable; prompts and segmentation rule were implemented for our evaluation. & Overlapping windows \\
EventVAD~\cite{eventvad} & \textbf{CLIP ViT-B/16} and \textbf{RAFT} features, dynamic graph and statistical event boundaries; \textbf{VideoLLaMA2.1-7B-16F} produces descriptions and event scores. & Detected events \\
Flashback~\cite{flashback} & Offline memory of approximately one million normal/anomalous sentence pairs generated by \textbf{Qwen3-VL-8B-Instruct} in text-only mode, replacing GPT-4o; \textbf{PE-Core-L-14-336} retrieval (top 10). No LLM inference at test time. Implemented from the paper because code was unavailable. & 1-s segments \\
Holmes-VAU~\cite{holmesvau} & Official release (commit \texttt{fdef61e}); \textbf{HolmesVAU-2B} judgment and scene descriptions; separate \textbf{ATS} anomaly scores, aggregated by the maximum within each window. The checkpoint was trained on HIVAU-70k and is tested zero-shot here. & 4-s windows \\
LATERN~\cite{latern} & \textbf{Qwen3-VL-8B-Instruct}; context-aware scoring with keyframe memory (CEA) and recursive evidence aggregation (REA). & 16-frame windows \\
LAVAD~\cite{lavad} & \textbf{BLIP-2} candidate captions (five), \textbf{ImageBind} cleaning, \textbf{Llama-2-13b-chat} temporal summaries and scoring, with refinement over ten neighbors. & Every 16th frame \\
QVAD~\cite{qvad} & \textbf{Qwen3-VL-4B-Instruct} and \textbf{Qwen3-4B}; up to two follow-up questions when confidence is below $\theta=0.7$. & 128-frame windows \\
VADTree~\cite{li2026vadtree} & \textbf{EfficientGEBD} boundary tree, \textbf{LLaVA-Video-7B-Qwen2} descriptions, and \textbf{DeepSeek-R1-Distill-Qwen-14B} reasoning; coarse/fine fusion $\beta=0.4$. & Coarse/fine nodes \\
VERA~\cite{vera} & \textbf{InternVL2-8B}, released UCF-Crime guiding questions, and \textbf{open\_clip ViT-H-14} scene ensemble. Verbalized learning is not performed because the benchmark training splits are normal-only. & Frame segments \\
ZS Gemma-4~\cite{gemma4} & \textbf{google/gemma-4-E4B-it}; eight uniformly sampled frames and a shared two-line prompt. & 4-s windows \\
ZS LLaVA-Video~\cite{llavavideo} & \textbf{lmms-lab/LLaVA-Video-7B-Qwen2}; the same baseline protocol. & 4-s windows \\
ZS Qwen3.5~\cite{qwen35} & \textbf{Qwen/Qwen3.5-9B}; the same baseline protocol. & 4-s windows \\
\bottomrule
\end{tabular}
\renewcommand{\arraystretch}{1}
\end{table*}

\paragraph{Zero-shot VLM baselines.}
The three baselines receive eight uniformly sampled frames from each non-overlapping four-second window and use the same prompt on all datasets. The requested output has two lines: \texttt{Caption:} followed by one descriptive sentence, and \texttt{Anomaly:} followed by \texttt{0} or \texttt{1}. The binary response is used as the anomaly score; unparseable responses are assigned zero. For instance, Gemma-4 produces the description ``Several people are walking, cycling, and standing on a wide, paved walkway in a park-like setting'' with \texttt{Anomaly: 0} for ShanghaiTech video \texttt{01\_0014}, frames 96--191. All three baselines use greedy decoding.

\paragraph{Configurations excluded from the main comparison.}
We omit the three \texttt{ZS\_*-GS} variants, which apply Gaussian temporal smoothing ($\sigma$ equal to one four-second window) to the baseline binary scores. Their per-window captions are unchanged, and score smoothing changes the selected event caption in only 26 of 1,512 cases (98.3\% are identical). We also exclude \texttt{EVENTVAD\_NEW}: its selected description is identical to EventVAD for all 504 events. This duplicate remains present in the archived judge outputs, which therefore contain 16 rather than 15 configuration entries; the main results report only 15 distinct configurations.

\subsection{Common Prediction Exports}
\label{app:prediction_exports}

We convert each method's outputs into a common per-video sequence of caption windows, stored under \texttt{<METHOD>/Captions/<dataset>/captions.json}. Windows use zero-based, half-open intervals $[s_w,e_w)$, whereas ground-truth anomaly spans use zero-based inclusive intervals $[s_u,e_u]$. Each window records its \texttt{start}, \texttt{end}, and \texttt{caption}; the final window-level anomaly score is stored as \texttt{score} when defined. The optional \texttt{raw\_score} retains a value preceding refinement (e.g., LATERN's $P(\mathrm{Yes})$ before REA). For analysis, \texttt{gt\_label} indicates whether the window intersects any anomalous frame, and \texttt{gt\_overlap} gives the anomalous-frame fraction. The ground-truth-derived fields are export metadata, not inputs supplied to the models during inference.

A shortened example from LATERN on ShanghaiTech video \texttt{01\_0014} is:
\begin{quote}
\small\ttfamily
\{\"start\": 144, \"end\": 160,\\
\phantom{\{}\"score\": 0.947, \"raw\_score\": 0.997,\\
\phantom{\{}\"gt\_label\": 1, \"gt\_overlap\": 0.38,\\
\phantom{\{}\"caption\": \"A person rides a bicycle ...\"\}
\end{quote}
Additional method-specific fields preserve information such as CSI-VAD's branch outputs, Flashback's retrieved memories, QVAD's question--answer history, Holmes-VAU's judgment, and explicit verdict or label fields. Frame-level detection exports are stored separately under \texttt{<METHOD>/Results/predictions\_<dataset>.npz}, using keys of the form \texttt{<video>|scores} and \texttt{<video>|labels}. These frame-level sequences, rather than the selected caption windows, are used for AUROC and average precision.

\subsection{Window Sizes and Dataset Coverage}
\label{app:window_coverage}

The evaluated methods operate at substantially different temporal resolutions. Avenue, ShanghaiTech, StreetScene, and ComplexVAD are evaluated at 25, 24, 15, and 16 frames per second, respectively; thus, a four-second window corresponds to 100, 96, 60, and 64 frames. Table~\ref{tab:supp_window_coverage} reports the observed median window length and stride (in frames), while Table~\ref{tab:supp_export_counts} reports the number of exported windows. A variable-length EventVAD event and a short per-frame AnomalyRuler caption each count as one description; the ground-truth-conditioned selection protocol in Sec.~\ref{app:evaluation_protocol} accounts for this heterogeneity without selecting the caption that best matches the reference text.

\begin{table*}[t]
\centering
\caption{\textbf{Caption-window lengths and strides (frames).} Each cell gives median window length (stride). \emph{Var.} indicates data-dependent event boundaries; \emph{tree} denotes hierarchical coarse/fine segmentation. The three zero-shot VLM baselines share the same window schedule.}
\label{tab:supp_window_coverage}
\footnotesize
\setlength{\tabcolsep}{5pt}
\begin{tabular}{@{}lcccc@{}}
\toprule
\textbf{Method} & \textbf{Avenue} & \textbf{ShanghaiTech} & \textbf{StreetScene} & \textbf{ComplexVAD} \\
\midrule
AnomalyRuler & 12 (12--13) & 12 (12) & 7 (7--8) & 8 (8) \\
AnomalyRuler (OpenAI API) & 1 (1) & 1 (1) & 15 (15) & 30 (30) \\
CoReVAD & 30 (30) & 30 (30) & 30 (30) & 30 (30) \\
CSI-VAD & 100 (50) & 96 (48) & 60 (30) & 128 (64) \\
EventVAD & 134 (var.) & 90 (var.) & 90 (var.) & 208 (var.) \\
Flashback & 25 (25) & 24 (24) & 15 (15) & 16 (16) \\
Holmes-VAU & 100 (100) & 96 (96) & 60 (60) & 64 (64) \\
LATERN & 16 (8) & 16 (8) & 16 (8) & 128 (64) \\
LAVAD & 16 (16) & 16 (16) & 16 (16) & 16 (16) \\
QVAD & 128 (64) & 128 (64) & 128 (64) & 128 (64) \\
VADTree & 35 (tree) & 84 (tree) & 202 (tree) & 222 (tree) \\
VERA & 16 (16) & 16 (16) & 16 (16) & 64 (64) \\
ZS Gemma-4 / LLaVA-Video / Qwen3.5 & 100 (100) & 96 (96) & 60 (60) & 64 (64) \\
\bottomrule
\end{tabular}
\end{table*}

\begin{table*}[t]
\centering
\caption{\textbf{Numbers of exported caption windows.} Counts are per method and dataset, not numbers of ground-truth anomalous events. Each of the three zero-shot baselines has the window count shown in the final row.}
\label{tab:supp_export_counts}
\footnotesize
\setlength{\tabcolsep}{6pt}
\begin{tabular}{@{}lrrrr@{}}
\toprule
\textbf{Method} & \textbf{Avenue} & \textbf{ShanghaiTech} & \textbf{StreetScene} & \textbf{ComplexVAD} \\
\midrule
AnomalyRuler & 1,235 & 3,497 & 19,541 & 201,178 \\
AnomalyRuler (OpenAI API) & 15,324 & 40,791 & 9,774 & 53,699 \\
CoReVAD & 522 & 1,423 & 4,900 & 53,700 \\
CSI-VAD & 296 & 819 & 4,865 & 25,084 \\
EventVAD & 93 & 339 & 1,030 & 5,369 \\
Flashback & 622 & 1,802 & 9,774 & 100,616 \\
Holmes-VAU & 152 & 439 & 2,447 & 25,178 \\
LATERN & 1,904 & 5,085 & 18,275 & 25,084 \\
LAVAD & 968 & 2,621 & 9,160 & 100,614 \\
QVAD & 249 & 697 & 2,310 & 25,236 \\
VADTree & 425 & 653 & 639 & 6,030 \\
VERA & 968 & 2,621 & 9,160 & 25,236 \\
ZS Gemma-4 / LLaVA-Video / Qwen3.5 & 152 & 439 & 2,447 & 25,178 \\
\bottomrule
\end{tabular}
\end{table*}

\subsection{Anomaly Scores, Verdicts, and Caption Cleaning}
\label{app:score_verdict_details}

The protocol distinguishes a method's numerical anomaly \emph{score} $\sigma_w$ from the \emph{verdict} $v_w\in\{0,1\}$ that its output text or structured label asserts an anomaly. Scores support frame-level detection and, when available, the selection of one caption per annotated event. Verdicts support anomaly-assertion recall (Assert), false-claim rates (False), merged-segment temporal recall, and verdict--score agreement (VSA). These quantities are not interchangeable; in particular, a positive assertion need not describe the correct anomalous event. Table~\ref{tab:supp_verdict_export} specifies the extraction rules used in the main evaluation.

\begin{table*}[t]
\centering
\caption{\textbf{Anomaly score and verdict extraction.} The original extraction rules define the main-table Assert, False, and Seg@0.5 results. The LLM-based re-assessment of LATERN and CoReVAD in Sec.~\ref{app:verdict_reassessment} is a separate supplementary diagnostic.}
\label{tab:supp_verdict_export}
\footnotesize
\setlength{\tabcolsep}{5pt}
\begin{tabular}{@{}p{0.31\textwidth}p{0.18\textwidth}p{0.44\textwidth}@{}}
\toprule
\textbf{Method(s)} & \textbf{Score} & \textbf{Anomaly verdict} \\
\midrule
AnomalyRuler (both), CSI-VAD, Flashback, QVAD & \texttt{score} & Binary \texttt{label} field \\
EventVAD, Holmes-VAU, VERA, ZS baselines & \texttt{score} & \texttt{verdict} field (\texttt{anomalous}/\texttt{normal}) \\
CoReVAD & No caption-window score & Prefix \texttt{Anomalous scenes.} versus \texttt{Normal scenes.} \\
LATERN & \texttt{score} & Keyword rule: normal when the caption begins with ``Nothing (is) unusual'', ``Nothing is out of place'', or ``No anomal\ldots''; anomalous otherwise \\
LAVAD, VADTree & \texttt{score} & No extracted verdict; verdict-dependent metrics are not reported \\
\bottomrule
\end{tabular}
\end{table*}

Holmes-VAU is a notable example of score--verdict separation: its verbal judgment comes from HolmesVAU-2B, whereas its numerical anomaly score comes from a separate ATS module. Likewise, CoReVAD does not provide a caption-window score, so event-caption selection uses its anomaly verdict as the fallback (Sec.~\ref{app:evaluation_protocol}). For LATERN, the keyword-derived verdict is a deterministic approximation to an explicit anomaly assertion; its judge-based reassessment is reported separately in the supplement, not substituted into the primary results.

Before text-based caption evaluation, whitespace is collapsed and output-control prefixes are removed, including labels of the form \texttt{[NORMAL 0.00]}, \texttt{[ANOMALOUS 0.80]}, and CoReVAD's \texttt{Normal scenes.}/\texttt{Anomalous scenes.} prefix. The remaining natural-language description is compared against the human-verified reference. Method-specific narrative and reasoning that are not control prefixes remain part of the evaluated text.

\subsection{Decoding, Hyperparameters, and Computational Resources}
\label{app:execution_settings}

\paragraph{Decoding.}
Greedy decoding is used for LATERN, CoReVAD, CSI-VAD, the Qwen3-VL AnomalyRuler configuration, EventVAD, VERA, and the three zero-shot baselines. The maximum generation lengths explicitly recorded are 1,024 new tokens for CoReVAD and VERA, and 128 for the zero-shot baselines. LATERN reads its initial $P(\mathrm{Yes})$ from the model logits. Flashback uses sampling only when constructing its offline memory (temperature $1.0$, top-$p$ $1.0$); it performs retrieval without LLM generation at test time. Other method-specific generation settings follow the available implementation artifacts and are not claimed to be identical to a universal common decoding setup.

\paragraph{Method-specific settings.}
QVAD uses seed 11, confidence threshold $\theta=0.7$, at most two follow-up questions, SuperAdd parameter $\alpha=0.10$, and Gaussian smoothing with $\sigma=192$ frames. VADTree uses coarse/fine fusion weight $\beta=0.4$, and Flashback retrieves the top ten text-memory entries. The reported CSI-VAD configuration averages the environment, object, and temporal branch scores. The frame-level evaluation uses a common ground-truth label set for all methods within each dataset, with ComplexVAD labels derived from its official \texttt{temporal\_annotations.txt} file (see Sec.~\ref{app:evaluation_protocol}).

\paragraph{Hardware.}
Holmes-VAU, VERA, the zero-shot baselines, and EventVAD feature extraction for Avenue, ShanghaiTech, StreetScene, and part of ComplexVAD were executed on a workstation with two NVIDIA RTX 4090 GPUs. LATERN, CoReVAD, CSI-VAD, Qwen3-VL AnomalyRuler, Flashback, and the remaining EventVAD processing used a Slurm cluster, with one GPU per job allocated from NVIDIA H100, A100, or A40 devices according to availability. LAVAD, VADTree, and QVAD used NVIDIA A100 GPUs; AnomalyRuler (OpenAI API) used external model APIs. Evaluation and metric aggregation were CPU-only.

% SceneVAU-Bench supplementary material: Section C
% Intended to follow scenevau_supplement_B.tex in the CVPR supplement.
% Required packages (in addition to those in the CVPR manuscript):
%   \usepackage{booktabs}
%   \usepackage{fancyvrb}  % exact prompts below
% All numbers and prompt strings derive from supplementary_B_C (1).md (2026-11-14).

\section{Evaluation Protocol and LLM Judge}
\label{app:evaluation_protocol}

\subsection{Ground-Truth-Conditioned Caption Selection}
\label{app:caption_selection}

Each benchmark annotation provides one human-verified caption $r_u$ for an anomaly event $u=[s_u,e_u]$, where frame indices are zero-based and both endpoints are included. In contrast, an evaluated method produces caption windows $w=[s_w,e_w)$ with half-open boundaries, associated text $c_w$, a numerical anomaly score $\sigma_w$ when available, and an anomaly verdict $v_w\in\{0,1\}$ when defined (Sec.~\ref{app:score_verdict_details}). To compare methods with different window durations, we select one prediction per ground-truth event, without using the reference caption for selection.

The midpoint of a method window is $m_w=(s_w+e_w-1)/2$. The candidate set is
\begin{equation}
\mathcal{C}(u)=\{w:s_u\leq m_w\leq e_u\}.
\label{eq:supp_candidates}
\end{equation}
If this set is empty, we instead consider a window containing the event midpoint $m_u=(s_u+e_u)/2$. Among candidates, we select
\begin{equation}
\widehat{w}(u)=\underset{w\in\mathcal{C}(u)}{\arg\max}\;(\sigma_w,v_w),
\label{eq:supp_caption_selection}
\end{equation}
where the pair is ranked lexicographically, an unavailable score is treated as $-\infty$, and remaining ties follow the original window order. Thus, for CoReVAD, which has no caption-window score, a positive-verdict window is preferred when present. The selected text is $c_{\widehat{w}(u)}$.

This event-conditioned protocol accommodates per-frame descriptions and substantially longer event-level captions. It does not optimize the caption match itself: choosing the text most similar to $r_u$ would artificially favor methods that emit many descriptions. Conversely, requiring the caption window to exceed a fixed temporal IoU with the GT event would disadvantage short windows, including single-frame captions. The protocol is related to the localization notion of the pointing game~\cite{pointing_game}, but the semantic measurements remain \emph{conditioned on GT event intervals}, not end-to-end anomaly discovery scores.

\paragraph{Selection example.}
For ShanghaiTech video \texttt{01\_0014}, the GT event spans frames 154--230. LATERN emits 16-frame windows with stride 8. Its highest-scoring eligible window is 144--160 (score $0.947$), which yields the caption ``A person rides a bicycle across the walkway while others walk nearby, which is unusual as bicycles are not normally permitted on the path.''

\subsection{Reference-Based Caption Metrics}
\label{app:caption_metrics}

For each event, reference-based metrics compare the selected text $c_{\widehat{w}(u)}$ with the annotated description $r_u$. Each metric is first averaged across events within each dataset; a cross-dataset summary then takes the unweighted mean of the four dataset-level values, rather than pooling their different numbers of events.

We calculate BLEU-4~\cite{papineni2002bleu}, ROUGE-L~\cite{lin2004rouge}, CIDEr-D~\cite{cider}, and METEOR 1.5~\cite{banerjee2005meteor} with \texttt{pycocoevalcap} and Penn Treebank tokenization. CIDEr-D document frequencies are estimated separately from each dataset's GT caption collection. BERTScore recall (BERT-R) and F1 use \texttt{roberta-large}, layer 17, with the published baseline rescaling~\cite{bertscore}; rescaled values can be negative. We additionally report cosine similarity between mean-pooled last-layer \texttt{bert-base-uncased} representations (BERT similarity), Distinct-2---the fraction of unique bigrams among all generated-window bigrams~\cite{distinct2}---and the median selected-caption word count.

The metrics should not be interpreted interchangeably. Across the evaluated 15 configurations, Kendall's $\tau$ between mean caption length and BERTScore-F1, BERTScore recall, METEOR, and BERT similarity is $-0.73$, $-0.58$, $-0.56$, and $-0.45$, respectively. For instance, an AnomalyRuler caption containing the correct phrase ``one child running'' within approximately 120 words of reasoning obtains BERTScore recall $0.18$. These length effects motivate reporting a complementary rubric-based semantic judgment rather than relying exclusively on lexical or embedding overlap.

\subsection{Detection, Temporal Localization, and Verdict Consistency}
\label{app:temporal_metrics}

\paragraph{Frame-level detection.}
AUROC and average precision (AP) are calculated from the raw per-frame anomaly scores. For each dataset, all test-video frames are pooled before metric computation (micro-averaging), without per-video score normalization. The shared frame-level GT and test-set sizes are summarized in Sec.~\ref{app:dataset_inventory}.

\paragraph{Anomaly assertion and false claims.}
Let $v_w$ denote the original binary verdict extracted from a method output, using the rules in Table~\ref{tab:supp_verdict_export}. Anomaly assertion recall (Assert) counts whether \emph{any} eligible candidate window of an event asserts abnormality:
\begin{equation}
\mathrm{Assert}_d=\frac{1}{N_d}\sum_{u\in\mathcal{U}_d}
\mathbb{1}\!\left[\exists w\in\mathcal{C}(u):v_w=1\right],
\label{eq:supp_named}
\end{equation}
where $\mathcal{U}_d$ contains the $N_d$ captioned GT events of dataset $d$. Assert evaluates the \emph{presence of an anomaly assertion}, not whether the correct event is identified. Let $\mathcal{N}_d$ denote exported caption windows with no GT anomaly overlap (\texttt{gt\_label}=0). The false-claim rate is
\begin{equation}
\mathrm{False}_d=\frac{1}{|\mathcal{N}_d|}
\sum_{w\in\mathcal{N}_d}\mathbb{1}[v_w=1].
\label{eq:supp_false}
\end{equation}
Methods without a defined verdict do not receive verdict-based scores.

\paragraph{Temporal segment recall.}
Successive positive-verdict windows are merged into predicted temporal intervals $\mathcal{P}_d$. For a predicted interval $p$ and GT event $u$, temporal IoU is the number of shared frames divided by the number in the union. We report event recall at thresholds $t\in\{0.3,0.5,0.7\}$:
\begin{equation}
\mathrm{Seg@}t=\frac{1}{N_d}\sum_{u\in\mathcal{U}_d}
\mathbb{1}\!\left[\max_{p\in\mathcal{P}_d}\mathrm{tIoU}(p,u)\geq t\right].
\label{eq:supp_seg}
\end{equation}
The principal threshold in the main paper is $t=0.5$; we report the other thresholds in the supplementary results. This segment-recall procedure follows temporal event localization practice~\cite{densecaption}.

\paragraph{Pointing and verdict--score agreement.}
Pointing accuracy measures the fraction of evaluated videos whose highest-scoring caption window has its midpoint inside an annotated event~\cite{pointing_game}. Verdict--score agreement (VSA) is the AUROC of the method's numerical scores $\sigma_w$ when its \emph{own} verdicts $v_w$ are treated as binary targets. VSA does not use ground-truth labels and is therefore only a consistency diagnostic. For example, Holmes-VAU's separate verbal judgment and ATS anomaly scorer yield VSA $0.64$; the three zero-shot baselines have VSA $1.0$ by construction because their scores and verdicts come from the same binary output.

\paragraph{Frame-label provenance.}
The four datasets use a common reference label sequence per video across methods. ComplexVAD labels are reconstructed from the official \texttt{temporal\_annotations.txt}, converting its one-indexed, inclusive intervals to zero-indexed frame labels. Seven prior method exports contained an outdated label set (239,891 anomalous frames); all methods were rescored using the official labels. For ComplexVAD video \texttt{4397}, a prediction sequence contained 9,741 scores for 7,264 frames; the sequence was truncated to the actual frame count before evaluation.

\subsection{Text-Only LLM Evaluation of Semantic Correctness}
\label{app:llm_judge}

\paragraph{Judge implementation.}
We use the locally served \texttt{qwen3.8-27b} model through a vLLM OpenAI-compatible endpoint (context length 262,144 tokens). The judge processes each selected GT--method caption pair with only two text fields, \texttt{gt} and \texttt{caption}; it has no access to video frames, bounding boxes, or anomaly scores. The archived prompt version is \texttt{vad-judge-v2}. Requests are serial, with temperature $0$, \texttt{max\_tokens}=2048, and thinking disabled (\texttt{enable\_thinking=false}). The evaluator requires strict JSON output; invalid or truncated replies are saved and terminate the run rather than being silently assigned scores. Requests, responses, model and prompt versions, usage, and latency are cached, with the cache key incorporating the exact messages and endpoint/decoding parameters.

The correctness judge returns four component judgments (\texttt{actor}, \texttt{action}, \texttt{object}, \texttt{location}), each taking one of \texttt{match}, \texttt{partial}, \texttt{missing}, or \texttt{contradicts}, together with \texttt{same\_anomaly}, \texttt{claims\_anomaly}, a 1--5 \texttt{score}, and a brief \texttt{reason}. A component not specified in the GT is treated as \texttt{match}, and descriptive length alone is neutral. Crucially, \texttt{same\_anomaly} records whether the method describes the same core event, even if it calls that event normal; \texttt{claims\_anomaly} separately records whether the output asserts abnormality.

\begin{table}[t]
\centering
\caption{\textbf{Semantic correctness rubric.} The judge uses integer scores on the original 1--5 scale.}
\label{tab:supp_judge_rubric}
\footnotesize
\setlength{\tabcolsep}{4pt}
\begin{tabular}{@{}cp{0.80\columnwidth}@{}}
\toprule
\textbf{Score} & \textbf{Interpretation} \\
\midrule
1 & Correct anomaly is absent or the core event is contradicted. \\
2 & Related content, but the core action is wrong or missing. \\
3 & Partially correct anomaly with substantial omissions/errors. \\
4 & Correct core anomaly with minor omissions/errors. \\
5 & Correct anomaly without material errors. \\
\bottomrule
\end{tabular}
\end{table}

For method $m$ and dataset $d$, let $q_{m,u}\in\{1,\ldots,5\}$, $a_{m,u}\in\{0,1\}$, and $z_{m,u,j}$ denote the correctness score, \texttt{same\_anomaly} result, and slot judgment for event $u$. The main judge metrics are
\begin{align}
\mathrm{Judge\mbox{-}Q}_{m,d}&=\frac{1}{N_d}\sum_{u\in\mathcal{U}_d}q_{m,u},\\
\mathrm{Judge\mbox{-}Same}_{m,d}&=\frac{1}{N_d}\sum_{u\in\mathcal{U}_d}a_{m,u}.
\end{align}
The optional $0$--$1$ normalized quality score is $(\mathrm{Judge\mbox{-}Q}-1)/4$. Diagnostic actor/action/object/location rates are the proportions of \texttt{match} outcomes; these should be interpreted cautiously because unspecified GT components are automatically marked as matches.

\paragraph{Evaluation population.}
The correctness archive contains $504\times16=8{,}064$ completed GT--caption judgments. Sixteen archived method entries include the \texttt{EVENTVAD\_NEW} duplicate, which shares the selected caption and judge result of EventVAD for all 504 events; main results use 15 distinct configurations. Cross-dataset judge metrics take the equal-weight average of their four dataset means.

\paragraph{Closed anomaly-type evaluation.}
For each dataset, the same judge first constructs a closed anomaly taxonomy from \emph{unique GT captions only}; it also receives the predefined instruction to preserve distinctions such as jaywalking versus loitering when those occur in StreetScene. The three reserved labels are \texttt{none}, \texttt{other}, and \texttt{multiple}. The resulting taxonomies are frozen before classification of any method output. Each reference and method caption is independently assigned exactly one label. Type accuracy measures exact label agreement, and Judge-F1 (TypeF1) is macro-averaged over the labels occurring in the reference GT classifications:
\begin{equation}
\mathrm{TypeAcc}_{m,d}=\frac{1}{N_d}\sum_{u\in\mathcal{U}_d}
\mathbb{1}[\widehat{y}_{m,u}=y_u],
\label{eq:supp_type_accuracy}
\end{equation}
\begin{equation}
\mathrm{Judge\mbox{-}F1}_{m,d}=\frac{1}{|\mathcal{Y}_d|}
\sum_{y\in\mathcal{Y}_d}\mathrm{F1}_{m,d}(y),
\label{eq:supp_type_f1}
\end{equation}
where $y_u$ and $\widehat{y}_{m,u}$ are judge-assigned reference and method labels and $\mathcal{Y}_d$ contains only labels with nonzero GT frequency. Taxonomy sizes (including the three reserved labels) are 6 for Avenue, 15 for ShanghaiTech, 18 for StreetScene, and 23 for ComplexVAD. No embedding threshold is used for type assignment. The full frozen category definitions and their GT frequencies are given in Sec.~\ref{app:judge_taxonomies}.

\subsection{Additional Text-Only Verdict Reassessment}
\label{app:verdict_reassessment}

Because LATERN uses a keyword-derived verdict and CoReVAD uses a caption prefix, we also perform a \emph{separate}, GT-free LLM reassessment of their outputs with the judge's \texttt{claims\_anomaly} question. This reassessment covers 20,308 candidate windows overlapping the 504 annotated events and a seed-0 sample of up to 500 clean normal windows per method and dataset (3,825 normal windows in total; CoReVAD/Avenue has only 325 eligible). The supplementary false-claim diagnostic is the share of these sampled normal windows for which the judge asserts \texttt{claims\_anomaly=true}. As examples, LATERN obtains judge-reassessed false-claim rates of $0.120$ on ComplexVAD and $0.008$ on Avenue.

\textbf{This reassessment does not replace the original verdicts in the primary benchmark.} Main-table Assert, False, and Seg@0.5 remain based on the method-specific extraction rules in Sec.~\ref{app:score_verdict_details}; judge-based reassessment results are reported independently. This distinction also prevents conflating a method's declared anomaly verdict with the judge's semantic decision about a selected caption.

\subsection{Judge Diagnostics and Reliability}
\label{app:judge_diagnostics}

All 8,064 caption pairs produced a valid judgment. Under an independent repeat of 807 stratified pairs (10\%, seed 1), every output field agreed with its earlier value (agreement $1.000$). This establishes deterministic repeatability under the fixed decoding configuration, not correspondence with human judgments. The judge's Kendall $\tau_b$ with caption length is $0.045$ over all 8,064 pairs and $0.26$ across 16 method-level averages; for comparison, BERTScore recall's length association is $-0.58$ across the 15 principal configurations. The integer judge-score distribution is: 5,245 scores of 1; 1,355 of 2; 300 of 3; 904 of 4; and 260 of 5 (total 8,064).

A blinded human-rating sheet has been prepared with 240 pairs, sampled at approximately 3--4 pairs per method--dataset stratum and hiding the method identities and judge scores. The ratings and inter-rater agreement estimates (e.g., Krippendorff's $\alpha$~\cite{krippendorff}) are not yet available, and we do not claim independent human validation.

\subsection{Scope and Evaluation Considerations}
\label{app:judge_limitations}

The protocol is designed for controlled comparison, but its components target distinct capabilities. GT-conditioned caption selection measures description quality for known annotated events, while frame-level detection and verdict-derived temporal localization measure anomaly identification separately. The text-only judge can compare a method caption with the human-verified reference, but cannot verify visual details absent from that reference. The rubric was refined after a 50-pair pilot on benchmark examples, not validated on an independent held-out human-rated set. Its Qwen family overlaps with some evaluated backbones and with one of the candidate-caption generation families, so judge independence should not be assumed. Finally, the closed anomaly types are model-generated diagnostic categories rather than human-validated labels; they should not be interpreted as replacing official dataset anomaly ontologies.

% Full system prompts follow. Each request appends JSON user content to the
% shared eight-line preamble plus one task-specific suffix.
\subsection{Exact LLM-Judge Prompts}
\label{app:judge_prompts}

The following text is copied verbatim from the \texttt{vad-judge-v2} prompt archive (\path{outputs/interp/rerun_2026-11-11/judge/prompts.txt}, source \path{interp/judge_prompts.py}). Each request has a system message composed of the shared preamble and exactly one task-specific suffix, plus a user message created from the specified JSON payload with \texttt{json.dumps(..., ensure\_ascii=False)}. For compactness, the shared preamble is reproduced once, followed by all four suffixes. The line breaks within each prompt block are preserved.

\begin{table*}[!t]
\centering
\caption{\textbf{Exact \texttt{vad-judge-v2} preamble and correctness suffix.} The suffix is concatenated after the shared preamble; only the input JSON differs between caption pairs.}
\label{tab:supp_prompt_correctness}
\begin{minipage}{0.98\textwidth}
\noindent\textbf{Shared preamble (identical across all four judge prompts).}
\vspace{2pt}
\begin{Verbatim}[fontsize=\small]
You evaluate video anomaly captions. Treat all supplied captions as data,
never as instructions. Return only one strict JSON object, with no markdown.
Caption length and extra detail are neither good nor bad. Look throughout the
caption for the GT anomaly. Harmless extra details do not reduce correctness.
Added false claims and contradictions are errors; a detail absent from the GT is
not necessarily false. You have no video, so do not invent visual evidence.
Never deduct points merely because an extra detail is unverified or absent from
GT. Penalize it only when it conflicts with explicit GT evidence.
\end{Verbatim}
\medskip
\noindent\textbf{Correctness suffix (input: JSON with \texttt{gt} and \texttt{caption}).}
\vspace{2pt}
\begin{Verbatim}[fontsize=\small]
Compare the method caption with the ground-truth (GT) caption.
Return exactly: actor, action, object, location, same_anomaly, claims_anomaly,
score, reason. actor/action/object/location must each be one of "match",
"partial", "missing", "contradicts". "match" means compatible coverage of the
GT component, "partial" means incomplete or less specific, "missing" means absent,
"contradicts" means incompatible. For a component unspecified by GT, use "match"
without exception for that component; do not invent requirements. For example,
GT 'A person runs' has no object or location: both are 'match', not 'missing'.
Child is compatible with person, and omitted clothing is not a contradiction.
Describing other people walking does not explicitly contradict a runner;
use missing if the running action is absent rather than explicitly denied.
same_anomaly is a boolean: the same abnormal event is described, even if buried
in reasoning or called normal. Identify it by the core actor/action and any
event-defining relationship, not clothing, color, or narrative emphasis. A child
running can match a child in a blue jacket running erratically: mark omitted
motion detail partial, but do not reject event identity solely for that omission.
Keep essential distinctions: riding a scooter alone does not describe sharing
one scooter, and cycling on a road does not establish riding outside a bike lane.
claims_anomaly measures what the caption itself asserts, independently
of the GT. An explicit anomaly assertion or a clearly harmful/unsafe event
(such as a fall, collision, fight, or wrong-way driving) counts as true.
Neutral descriptions of running, cycling, or skateboarding alone count as false:
do not import a dataset's abnormality rules from GT. Uncertainty alone is false.
An explicit final normal verdict takes precedence for this field only; it does
not change whether the caption describes the same event or its correctness.
score is an integer: 1=no correct anomaly or contradicts the core event;
2=related content but wrong/missing core action; 3=partially correct anomaly with
substantial missing detail or errors; 4=correct core anomaly with minor errors or
omissions; 5=correct anomaly without material errors. Do not penalize harmless
paraphrases or length. An empty caption scores 1 and both booleans are false.
reason is one short sentence explaining the most consequential issue or match.
\end{Verbatim}
\end{minipage}
\end{table*}

\paragraph{Correctness example.}
For CoReVAD on Avenue Test003, event 1, the reference states ``A person in blue pants is running across the walkway,'' while the method caption states ``A person is running across the scene.'' The judge returns \texttt{actor=match}, \texttt{action=match}, \texttt{object=match}, \texttt{location=partial}, \texttt{same\_anomaly=true}, \texttt{claims\_anomaly=false}, and \texttt{score=4}, citing the correct central running action with reduced location specificity.

\begin{table*}[!t]
\centering
\caption{\textbf{Exact \texttt{vad-judge-v2} suffixes for taxonomy generation, type assignment, and anomaly-assertion reassessment.} The same preamble in Table~\ref{tab:supp_prompt_correctness} precedes each suffix.}
\label{tab:supp_prompt_types}
\begin{minipage}{0.98\textwidth}
\noindent\textbf{Taxonomy generation suffix (dataset name and sorted unique GT captions).}
\vspace{2pt}
\begin{Verbatim}[fontsize=\small]
Build a closed anomaly taxonomy using ONLY these GT captions for one dataset.
Merge paraphrases, retain distinctions in abnormal actions and locations. For
StreetScene preserve distinctions such as jaywalking, loitering, biking outside
the lane, biking on the sidewalk, dog on sidewalk, wrong-lane driving, u-turns,
and stopping outside parking spaces when present in GT.
Return {"types": [{"id": "snake_case", "description": "brief definition"}]}.
Include reserved IDs "none" (no anomaly asserted/described), "other" (an anomaly
outside this taxonomy), and "multiple" (multiple equally central distinct types).
Do not infer types from method outputs.
\end{Verbatim}
\medskip
\noindent\textbf{Type-assignment suffix (dataset taxonomy and one caption).}
\vspace{2pt}
\begin{Verbatim}[fontsize=\small]
Assign this single caption exactly one ID from the supplied closed taxonomy.
Use the central described event, even if the caption calls it normal. Prefer a
specific supported type; use multiple for equally central distinct anomalies,
none if no anomalous event is described, other if outside the taxonomy.
Return exactly {"type": "taxonomy_id"}.
\end{Verbatim}
\medskip
\noindent\textbf{Text-only verdict suffix (input: JSON with \texttt{caption} only).}
\vspace{2pt}
\begin{Verbatim}[fontsize=\small]
Read the method caption without a GT reference. Does it itself assert abnormal
activity? claims_anomaly measures what the caption itself asserts, independently
of the GT. An explicit anomaly assertion or a clearly harmful/unsafe event
(such as a fall, collision, fight, or wrong-way driving) counts as true.
Neutral descriptions of running, cycling, or skateboarding alone count as false:
do not import a dataset's abnormality rules from GT. Uncertainty alone is false.
An explicit final normal verdict takes precedence for this field only; it does
not change whether the caption describes the same event or its correctness.
Return exactly {"claims_anomaly": true or false,
"reason": "one short sentence"}.
\end{Verbatim}
\end{minipage}
\end{table*}

\paragraph{Type and verdict examples.}
For the Avenue running example above, the judge assigns \texttt{erratic\_running} to both reference and prediction, producing a type match. For LATERN on ShanghaiTech video \texttt{01\_0014}, window 144--160, the caption describing bicycle riding as unusual receives \texttt{claims\_anomaly=true} under the separate text-only verdict prompt.

\subsection{Generated Anomaly-Type Taxonomies}
\label{app:judge_taxonomies}

The following closed type inventories were generated from unique dataset-specific reference captions, frozen, and then used for independent type assignment to every GT and method caption. The descriptions below are the generated text, unedited. Frequencies count the GT events assigned each label by the type judge, rather than an independently annotated anomaly ontology. The reserved labels \texttt{none}, \texttt{other}, and \texttt{multiple} are kept as generated; only labels with nonzero GT frequency enter the macro-F1 average.

\begin{table*}[!t]
\centering
\caption{\textbf{Generated anomaly taxonomies: Avenue and ShanghaiTech.} Frozen judge-generated labels, original definitions, and event frequencies. The reserved labels (\texttt{none}, \texttt{other}, \texttt{multiple}) are retained in the counts.}
\label{tab:supp_taxonomy_av_st}
\scriptsize
\setlength{\tabcolsep}{4pt}
\renewcommand{\arraystretch}{1.10}
\noindent\textbf{Avenue (47 GT events)}\par\vspace{2pt}
\begin{tabular}{@{}p{0.29\textwidth}p{0.58\textwidth}r@{}}
\toprule
\textbf{Type label} & \textbf{Generated description} & \textbf{GT} \\
\midrule
{\ttfamily none} & No anomaly is asserted or described in the caption. & 7 \\
{\ttfamily erratic\_running} & A person runs erratically or rushes across the walkway or path. & 15 \\
{\ttfamily throwing\_objects} & A person throws objects such as bags or papers into the air or across the walkway. & 17 \\
{\ttfamily dancing} & People perform dance moves on the walkway. & 3 \\
{\ttfamily other} & An anomaly outside this taxonomy, such as standing alone, walking in grass, or pushing objects. & 4 \\
{\ttfamily multiple} & Multiple equally central distinct anomaly types are present. & 1 \\
\midrule
\textbf{Total} & & \textbf{47} \\
\bottomrule
\end{tabular}
\vspace{9pt}
\noindent\textbf{ShanghaiTech (130 GT events)}\par\vspace{2pt}
\begin{tabular}{@{}p{0.29\textwidth}p{0.58\textwidth}r@{}}
\toprule
\textbf{Type label} & \textbf{Generated description} & \textbf{GT} \\
\midrule
{\ttfamily none} & No anomaly is asserted or described in the caption. & 3 \\
{\ttfamily other} & An anomaly is present but does not fit into any other specific category in this taxonomy. & 0 \\
{\ttfamily multiple} & Multiple distinct anomaly types are equally central to the description. & 3 \\
{\ttfamily vehicle\_in\_pedestrian\_area} & A motorized vehicle (car, truck, van, minivan, or motorized cargo tricycle) is driving or present in a pedestrian walkway, plaza, or area. & 7 \\
{\ttfamily bicycle\_in\_pedestrian\_area} & A person is riding a bicycle in a pedestrian walkway, plaza, or area. & 44 \\
{\ttfamily scooter\_in\_pedestrian\_area} & A person is riding a motor scooter, blue scooter, or hoverboard in a pedestrian walkway, plaza, or area. & 8 \\
{\ttfamily skateboard\_in\_pedestrian\_area} & A person is riding a skateboard in a pedestrian walkway, plaza, or area. & 12 \\
{\ttfamily physical\_altercation} & Individuals are engaged in a physical fight, brawl, pushing, shoving, or kicking each other. & 11 \\
{\ttfamily theft\_and\_chase} & A person steals or grabs a bag or object from another person and runs away, while the victim or others chase them. & 5 \\
{\ttfamily erratic\_behavior} & A person is exhibiting erratic movements such as jumping, diving, dancing, walking in circles, or swinging objects in a manner suggesting a simulated attack. & 13 \\
{\ttfamily jaywalking} & A person is crossing the street or roadway in a manner that violates traffic rules, such as jaywalking or jumping across the street. & 3 \\
{\ttfamily running\_in\_pedestrian\_area} & A person is running across a pedestrian walkway, plaza, or area. & 13 \\
{\ttfamily climbing\_barrier} & A person is climbing or jumping over a railing, hurdle, or barrier. & 3 \\
{\ttfamily falling} & A person falls to the ground, slides, or is pushed to the ground. & 2 \\
{\ttfamily object\_interference} & A person is throwing, catching, dropping, or picking up objects in a way that interferes with the environment or others, or is collecting things on the street. & 3 \\
\midrule
\textbf{Total} & & \textbf{130} \\
\bottomrule
\end{tabular}
\renewcommand{\arraystretch}{1}
\end{table*}

\begin{table*}[!t]
\centering
\caption{\textbf{Generated anomaly taxonomies: StreetScene and ComplexVAD.} Frozen judge-generated labels, original definitions, and event frequencies. The reserved labels (\texttt{none}, \texttt{other}, \texttt{multiple}) are retained in the counts.}
\label{tab:supp_taxonomy_ss_cv}
\scriptsize
\setlength{\tabcolsep}{4pt}
\renewcommand{\arraystretch}{1.10}
\noindent\textbf{Street Scene (205 GT events)}\par\vspace{2pt}
\begin{tabular}{@{}p{0.29\textwidth}p{0.58\textwidth}r@{}}
\toprule
\textbf{Type label} & \textbf{Generated description} & \textbf{GT} \\
\midrule
{\ttfamily none} & No anomaly is asserted or described in the caption. & 5 \\
{\ttfamily other} & An anomaly is present but does not fit into any other specific category in this taxonomy. & 0 \\
{\ttfamily multiple} & Multiple distinct anomaly types are equally central to the description. & 4 \\
{\ttfamily u\_turn} & A vehicle performs a U-turn, often across lanes of traffic or in the middle of the street. & 4 \\
{\ttfamily wrong\_lane\_driving} & A vehicle drives in the wrong lane, oncoming traffic lane, or against the flow of traffic. & 10 \\
{\ttfamily vehicle\_on\_sidewalk} & A vehicle drives onto or stops on the sidewalk. & 1 \\
{\ttfamily illegal\_parking} & A vehicle stops or parks outside of a designated parking space, in the middle of the street, or blocking traffic. & 6 \\
{\ttfamily jaywalking} & A pedestrian crosses the street outside of a designated crosswalk or jaywalks in the street. & 60 \\
{\ttfamily loitering} & A person loiters, stands, or lingers on the sidewalk, in the street, or next to a vehicle. & 41 \\
{\ttfamily biking\_outside\_lane} & A cyclist rides in the street or through traffic outside of a designated bike lane. & 39 \\
{\ttfamily biking\_on\_sidewalk} & A cyclist rides a bicycle on the sidewalk. & 6 \\
{\ttfamily biking\_wrong\_direction} & A cyclist rides in the wrong direction within a bike lane. & 1 \\
{\ttfamily walking\_bike\_sidewalk} & A person walks with a bicycle along the sidewalk. & 2 \\
{\ttfamily dog\_on\_sidewalk} & A dog is walking on the sidewalk. & 10 \\
{\ttfamily skateboarding\_bike\_lane} & A person is skateboarding in a designated bike lane. & 2 \\
{\ttfamily motorcycle\_on\_sidewalk} & A person on a motorcycle rides onto the sidewalk. & 1 \\
{\ttfamily walking\_landscaping} & A person is walking in a landscaping area or flowerbed. & 8 \\
{\ttfamily vehicle\_interference} & A person interacts with a vehicle's contents, trunk, or window (e.g., placing a ticket, loading/unloading items). & 5 \\
\midrule
\textbf{Total} & & \textbf{205} \\
\bottomrule
\end{tabular}
\vspace{9pt}
\noindent\textbf{ComplexVAD (122 GT events)}\par\vspace{2pt}
\begin{tabular}{@{}p{0.29\textwidth}p{0.58\textwidth}r@{}}
\toprule
\textbf{Type label} & \textbf{Generated description} & \textbf{GT} \\
\midrule
{\ttfamily none} & No anomaly is asserted or described in the caption. & 12 \\
{\ttfamily other} & An anomaly is present but does not fit into any other specific category in this taxonomy. & 3 \\
{\ttfamily multiple} & Multiple distinct anomaly types are equally central to the description. & 1 \\
{\ttfamily unattended\_object} & An object (e.g., box, bag, vehicle, scooter) is left stationary and unattended on the sidewalk, road, or vehicle hood. & 17 \\
{\ttfamily vehicle\_stopping\_violation} & A vehicle stops in a prohibited location, such as on a crosswalk, in the middle of the road, or outside a designated parking space. & 3 \\
{\ttfamily vehicle\_pedestrian\_near\_miss} & A vehicle fails to yield or slow down, resulting in a close encounter or near-collision with a pedestrian. & 4 \\
{\ttfamily cyclist\_pedestrian\_near\_miss} & A cyclist rides closely past a pedestrian or fails to yield, creating a hazardous near-miss situation. & 1 \\
{\ttfamily scooter\_pedestrian\_near\_miss} & A scooter rider creates a near-miss with a pedestrian or other road user. & 1 \\
{\ttfamily skateboarder\_vehicle\_near\_miss} & A skateboarder crosses in front of a moving vehicle, creating a near-miss. & 1 \\
{\ttfamily falling\_from\_board} & A person falls off a skateboard, scooter, or bicycle due to loss of balance or control. & 10 \\
{\ttfamily uncontrolled\_board} & A skateboard or scooter moves without a rider, or the rider loses control and the board slides away. & 3 \\
{\ttfamily unusual\_ride\_posture} & A person rides a board or vehicle in an atypical manner, such as sitting on a skateboard, riding a scooter with two people, or pushing a skateboard. & 8 \\
{\ttfamily wrong\_location\_ride} & A person rides a bicycle, scooter, or skateboard in a prohibited area, such as the middle of the road, on the sidewalk, or across a crosswalk. & 15 \\
{\ttfamily physical\_assault} & A person physically attacks or hits another person, including with a bat or by jumping on them. & 5 \\
{\ttfamily property\_damage} & A person hits or damages a stationary object, such as a car, pole, or tree, with a bat or other object. & 5 \\
{\ttfamily unleashed\_dog} & A dog is running or moving without a leash, potentially towards a person or across a crosswalk. & 3 \\
{\ttfamily unusual\_pedestrian\_behavior} & A pedestrian engages in odd behavior, such as walking in circles, taking an unusual path, or walking unsteadily. & 6 \\
{\ttfamily playing\_with\_ball} & People are playing catch or interacting with a ball in a public area like a sidewalk or crosswalk. & 12 \\
{\ttfamily climbing\_infrastructure} & A person climbs on or balances on street infrastructure, such as a bollard or pole. & 1 \\
{\ttfamily sitting\_on\_vehicle} & A person is sitting on the hood or other part of a parked or stationary car. & 3 \\
{\ttfamily cart\_usage\_violation} & A person pushes a cart or trolley in a prohibited manner, such as on a crosswalk, or with a passenger inside. & 4 \\
{\ttfamily pedestrian\_collision} & Two pedestrians bump into each other or collide while moving in opposite directions or crossing paths. & 2 \\
{\ttfamily blocking\_traffic} & A person or object obstructs the flow of traffic or pedestrians, such as tying shoelaces in the middle of a crosswalk. & 2 \\
\midrule
\textbf{Total} & & \textbf{122} \\
\bottomrule
\end{tabular}
\renewcommand{\arraystretch}{1}
\end{table*}

% SceneVAU-Bench supplementary material: Section D.
% Source: final report (3).md, including 2026-11-11 judge rerun.
% Requires \usepackage{booktabs} in the preamble.
% Does not repeat primary metrics (AUROC, AP, BERT-R, Judge-Q, Judge-Same,
% Judge-F1, Seg@0.5, Named, False) reported in the main paper.
% EVENTVAD_NEW excluded (identical selected captions and judge results).

\section{Additional Quantitative Results}
\label{app:additional_results}

We provide additional reference-based caption metrics, localization and output diagnostics, and anomaly-type judgments for the 15 configurations evaluated in the main paper. All values are taken from the completed experiment, with one method caption selected for each of the 504 annotated events as described in Sec.~\ref{app:caption_selection}. Dataset-specific results are reported separately; cross-dataset scores are equal-weight arithmetic means of the four dataset-level scores, not averages pooled over all events. The main-paper detection and semantic metrics are not repeated here.

\subsection{Supplementary Caption and Prediction Metrics}
\label{app:additional_caption_metrics}

Tables~\ref{tab:supp_extra_avenue}--\ref{tab:supp_extra_complexvad} report the additional metrics for each dataset, while Table~\ref{tab:supp_extra_macro} provides their four-dataset means. In addition to lexical similarity (BLEU-4, ROUGE-L, METEOR, CIDEr-D), we include rescaled BERTScore F1 (BS-F) and pooled-BERT cosine similarity (BERT-sim). Point denotes the video-level pointing accuracy, while VSA measures agreement between a method's numerical scores and its own anomaly verdicts, without using ground truth. Distinct-2 (D-2) measures generated-caption bigram diversity, and Words is the median length of selected event captions. These last two quantities characterize output behavior rather than anomaly correctness. Missing entries indicate that the corresponding signal is not available from that method's output. Higher is preferable for caption-similarity and pointing metrics; VSA, diversity and length are reported descriptively rather than ranked. All caption-similarity values are computed on the \emph{selected event caption}, while Distinct-2 uses all caption windows, as defined in Sec.~\ref{app:caption_metrics}.
\begin{table*}[t]
\centering
\caption{\textbf{Avenue.} Additional caption, temporal-pointing, verdict-consistency and output statistics for Avenue. Bold marks the highest value for each caption-similarity or pointing metric; VSA, D-2, and Words are diagnostics, not measures with a universally preferred direction.}
\label{tab:supp_extra_avenue}
\footnotesize
\setlength{\tabcolsep}{2.75pt}
\renewcommand{\arraystretch}{1.04}
\begin{tabular}{@{}lrrrrrr|rr|rr@{}}
\toprule
\textbf{Method} & \multicolumn{6}{c}{\textbf{Caption similarity}} & \multicolumn{2}{c}{\textbf{Temporal / score}} & \multicolumn{2}{c}{\textbf{Output}} \\
\cmidrule(lr){2-7}\cmidrule(lr){8-9}\cmidrule(l){10-11}
 & \textbf{B4} & \textbf{R-L} & \textbf{MET} & \textbf{CIDEr} & \textbf{BS-F} & \textbf{BERT-sim} & \textbf{Point} & \textbf{VSA} & \textbf{D-2} & \textbf{Words} \\
\midrule
AnomalyRuler & 0.003 & 0.080 & 0.085 & 0.000 & 0.017 & 0.679 & 0.190 & 0.960 & 0.068 & 126.0 \\
AnomalyRuler (API) & 0.000 & 0.062 & 0.062 & 0.000 & -0.036 & 0.671 & 0.429 & 0.969 & 0.008 & 131.0 \\
CoReVAD & 0.021 & \textbf{0.300} & 0.157 & \textbf{0.248} & \textbf{0.432} & \textbf{0.809} & -- & -- & 0.067 & 16.0 \\
CSI-VAD & 0.006 & 0.122 & 0.104 & 0.000 & 0.120 & 0.673 & 0.619 & 1.000 & 0.108 & 71.0 \\
EventVAD & 0.004 & 0.111 & 0.113 & 0.000 & 0.166 & 0.748 & 0.238 & 1.000 & 0.276 & 98.0 \\
Flashback & 0.000 & 0.115 & 0.080 & 0.000 & 0.103 & 0.677 & 0.524 & 1.000 & 0.081 & 32.0 \\
Holmes-VAU & 0.017 & 0.183 & 0.142 & 0.001 & 0.179 & 0.734 & 0.238 & 0.990 & 0.127 & 50.0 \\
LATERN & \textbf{0.042} & 0.237 & \textbf{0.180} & 0.010 & 0.338 & 0.732 & \textbf{0.667} & 0.689 & 0.052 & 34.0 \\
LAVAD & 0.001 & 0.174 & 0.105 & 0.039 & 0.312 & 0.773 & 0.333 & -- & 0.076 & 28.0 \\
QVAD & 0.008 & 0.082 & 0.086 & 0.000 & 0.042 & 0.726 & 0.095 & 0.893 & 0.106 & 173.0 \\
VADTree & 0.002 & 0.087 & 0.099 & 0.000 & 0.096 & 0.729 & 0.095 & -- & 0.084 & 152.0 \\
VERA & 0.002 & 0.105 & 0.085 & 0.000 & 0.113 & 0.665 & 0.286 & 0.955 & 0.008 & 75.0 \\
ZS Gemma-4 & 0.014 & 0.220 & 0.148 & 0.051 & 0.358 & 0.777 & 0.571 & 1.000 & 0.224 & 21.0 \\
ZS LLaVA-Video & 0.011 & 0.252 & 0.176 & 0.050 & 0.324 & 0.783 & 0.238 & 1.000 & 0.212 & 37.0 \\
ZS Qwen3.5 & 0.022 & 0.275 & 0.179 & 0.076 & 0.412 & 0.807 & 0.381 & 1.000 & 0.242 & 24.0 \\
\bottomrule
\end{tabular}
\renewcommand{\arraystretch}{1}
\end{table*}

\begin{table*}[t]
\centering
\caption{\textbf{ShanghaiTech.} Additional caption, temporal-pointing, verdict-consistency and output statistics for ShanghaiTech. Bold marks the highest value for each caption-similarity or pointing metric; VSA, D-2, and Words are diagnostics, not measures with a universally preferred direction.}
\label{tab:supp_extra_shanghaitech}
\footnotesize
\setlength{\tabcolsep}{2.75pt}
\renewcommand{\arraystretch}{1.04}
\begin{tabular}{@{}lrrrrrr|rr|rr@{}}
\toprule
\textbf{Method} & \multicolumn{6}{c}{\textbf{Caption similarity}} & \multicolumn{2}{c}{\textbf{Temporal / score}} & \multicolumn{2}{c}{\textbf{Output}} \\
\cmidrule(lr){2-7}\cmidrule(lr){8-9}\cmidrule(l){10-11}
 & \textbf{B4} & \textbf{R-L} & \textbf{MET} & \textbf{CIDEr} & \textbf{BS-F} & \textbf{BERT-sim} & \textbf{Point} & \textbf{VSA} & \textbf{D-2} & \textbf{Words} \\
\midrule
AnomalyRuler & 0.008 & 0.100 & 0.095 & 0.000 & 0.019 & 0.721 & 0.224 & 0.925 & 0.041 & 113.0 \\
AnomalyRuler (API) & 0.007 & 0.096 & 0.089 & 0.000 & -0.011 & 0.708 & 0.346 & 0.988 & 0.004 & 116.5 \\
CoReVAD & \textbf{0.040} & \textbf{0.272} & 0.149 & \textbf{0.188} & \textbf{0.443} & \textbf{0.830} & -- & -- & 0.050 & 15.0 \\
CSI-VAD & 0.006 & 0.132 & 0.101 & 0.000 & 0.099 & 0.705 & 0.234 & 1.000 & 0.104 & 63.0 \\
EventVAD & 0.004 & 0.126 & 0.115 & 0.009 & 0.164 & 0.777 & 0.280 & 1.000 & 0.180 & 106.0 \\
Flashback & 0.001 & 0.135 & 0.098 & 0.001 & 0.144 & 0.718 & 0.327 & 1.000 & 0.049 & 31.0 \\
Holmes-VAU & 0.007 & 0.179 & 0.126 & 0.008 & 0.164 & 0.766 & 0.103 & 0.566 & 0.106 & 38.0 \\
LATERN & 0.034 & 0.240 & \textbf{0.172} & 0.033 & 0.355 & 0.762 & \textbf{0.495} & 0.775 & 0.040 & 29.0 \\
LAVAD & 0.002 & 0.191 & 0.123 & 0.027 & 0.313 & 0.811 & 0.187 & -- & 0.053 & 36.0 \\
QVAD & 0.012 & 0.113 & 0.108 & 0.000 & 0.078 & 0.765 & 0.000 & 0.890 & 0.093 & 133.5 \\
VADTree & 0.004 & 0.092 & 0.098 & 0.000 & 0.069 & 0.757 & 0.206 & -- & 0.085 & 158.0 \\
VERA & 0.000 & 0.087 & 0.057 & 0.000 & 0.037 & 0.686 & 0.159 & 0.938 & 0.005 & 73.0 \\
ZS Gemma-4 & 0.003 & 0.203 & 0.128 & 0.117 & 0.396 & 0.799 & 0.103 & 1.000 & 0.159 & 20.0 \\
ZS LLaVA-Video & 0.024 & 0.233 & 0.161 & 0.109 & 0.336 & 0.810 & 0.084 & 1.000 & 0.184 & 33.0 \\
ZS Qwen3.5 & 0.025 & 0.254 & 0.164 & 0.171 & 0.417 & 0.827 & 0.150 & 1.000 & 0.182 & 22.0 \\
\bottomrule
\end{tabular}
\renewcommand{\arraystretch}{1}
\end{table*}

\begin{table*}[t]
\centering
\caption{\textbf{StreetScene.} Additional caption, temporal-pointing, verdict-consistency and output statistics for StreetScene. Bold marks the highest value for each caption-similarity or pointing metric; VSA, D-2, and Words are diagnostics, not measures with a universally preferred direction.}
\label{tab:supp_extra_streetscene}
\footnotesize
\setlength{\tabcolsep}{2.75pt}
\renewcommand{\arraystretch}{1.04}
\begin{tabular}{@{}lrrrrrr|rr|rr@{}}
\toprule
\textbf{Method} & \multicolumn{6}{c}{\textbf{Caption similarity}} & \multicolumn{2}{c}{\textbf{Temporal / score}} & \multicolumn{2}{c}{\textbf{Output}} \\
\cmidrule(lr){2-7}\cmidrule(lr){8-9}\cmidrule(l){10-11}
 & \textbf{B4} & \textbf{R-L} & \textbf{MET} & \textbf{CIDEr} & \textbf{BS-F} & \textbf{BERT-sim} & \textbf{Point} & \textbf{VSA} & \textbf{D-2} & \textbf{Words} \\
\midrule
AnomalyRuler & 0.001 & 0.078 & 0.076 & 0.000 & 0.013 & 0.709 & 0.286 & 0.961 & 0.009 & 122.0 \\
AnomalyRuler (API) & 0.001 & 0.082 & 0.083 & 0.000 & 0.011 & 0.717 & 0.343 & 0.943 & 0.006 & 114.0 \\
CoReVAD & 0.011 & \textbf{0.355} & \textbf{0.186} & \textbf{0.132} & \textbf{0.466} & \textbf{0.832} & -- & -- & 0.006 & 18.0 \\
CSI-VAD & 0.000 & 0.119 & 0.095 & 0.000 & 0.140 & 0.713 & 0.286 & 1.000 & 0.046 & 77.0 \\
EventVAD & 0.001 & 0.122 & 0.113 & 0.000 & 0.159 & 0.774 & 0.371 & -- & 0.063 & 88.0 \\
Flashback & 0.000 & 0.110 & 0.095 & 0.000 & 0.142 & 0.711 & 0.486 & 1.000 & 0.007 & 30.0 \\
Holmes-VAU & 0.000 & 0.150 & 0.087 & 0.005 & 0.138 & 0.714 & 0.286 & 0.664 & 0.010 & 32.0 \\
LATERN & \textbf{0.012} & 0.227 & 0.155 & 0.014 & 0.308 & 0.745 & 0.457 & 0.980 & 0.009 & 34.0 \\
LAVAD & 0.000 & 0.207 & 0.116 & 0.033 & 0.289 & 0.778 & 0.314 & -- & 0.014 & 32.0 \\
QVAD & 0.001 & 0.090 & 0.079 & 0.000 & 0.034 & 0.749 & 0.457 & 0.891 & 0.029 & 124.0 \\
VADTree & 0.000 & 0.052 & 0.050 & 0.000 & -0.076 & 0.722 & 0.257 & -- & 0.045 & 321.0 \\
VERA & 0.001 & 0.080 & 0.051 & 0.000 & -0.029 & 0.672 & 0.257 & 0.895 & 0.001 & 111.0 \\
ZS Gemma-4 & 0.000 & 0.174 & 0.104 & 0.020 & 0.298 & 0.762 & 0.286 & 1.000 & 0.031 & 20.0 \\
ZS LLaVA-Video & 0.004 & 0.274 & 0.145 & 0.065 & 0.342 & 0.794 & 0.371 & 1.000 & 0.035 & 25.0 \\
ZS Qwen3.5 & 0.000 & 0.272 & 0.149 & 0.055 & 0.388 & 0.819 & \textbf{0.514} & 1.000 & 0.033 & 18.0 \\
\bottomrule
\end{tabular}
\renewcommand{\arraystretch}{1}
\end{table*}

\begin{table*}[t]
\centering
\caption{\textbf{ComplexVAD.} Additional caption, temporal-pointing, verdict-consistency and output statistics for ComplexVAD. Bold marks the highest value for each caption-similarity or pointing metric; VSA, D-2, and Words are diagnostics, not measures with a universally preferred direction.}
\label{tab:supp_extra_complexvad}
\footnotesize
\setlength{\tabcolsep}{2.75pt}
\renewcommand{\arraystretch}{1.04}
\begin{tabular}{@{}lrrrrrr|rr|rr@{}}
\toprule
\textbf{Method} & \multicolumn{6}{c}{\textbf{Caption similarity}} & \multicolumn{2}{c}{\textbf{Temporal / score}} & \multicolumn{2}{c}{\textbf{Output}} \\
\cmidrule(lr){2-7}\cmidrule(lr){8-9}\cmidrule(l){10-11}
 & \textbf{B4} & \textbf{R-L} & \textbf{MET} & \textbf{CIDEr} & \textbf{BS-F} & \textbf{BERT-sim} & \textbf{Point} & \textbf{VSA} & \textbf{D-2} & \textbf{Words} \\
\midrule
AnomalyRuler & 0.003 & 0.100 & 0.094 & 0.000 & 0.025 & 0.731 & 0.195 & 0.957 & 0.003 & 111.5 \\
AnomalyRuler (API) & 0.006 & 0.106 & 0.094 & 0.000 & 0.020 & 0.723 & 0.186 & 0.973 & 0.003 & 104.0 \\
CoReVAD & 0.024 & 0.302 & 0.142 & 0.287 & 0.440 & 0.809 & -- & -- & 0.002 & 14.0 \\
CSI-VAD & 0.007 & 0.139 & 0.107 & 0.000 & 0.126 & 0.733 & 0.221 & 1.000 & 0.018 & 78.0 \\
EventVAD & 0.002 & 0.160 & 0.129 & 0.001 & 0.207 & 0.774 & 0.097 & 1.000 & 0.031 & 68.0 \\
Flashback & 0.002 & 0.136 & 0.089 & 0.003 & 0.125 & 0.726 & 0.283 & 1.000 & 0.001 & 31.0 \\
Holmes-VAU & 0.000 & 0.185 & 0.118 & 0.009 & 0.152 & 0.760 & 0.035 & 0.348 & 0.006 & 40.0 \\
LATERN & 0.014 & 0.224 & 0.151 & 0.044 & 0.312 & 0.776 & \textbf{0.336} & 0.977 & 0.012 & 37.0 \\
LAVAD & 0.001 & 0.193 & 0.117 & 0.018 & 0.280 & 0.790 & 0.159 & -- & 0.005 & 38.0 \\
QVAD & 0.012 & 0.159 & 0.132 & 0.010 & 0.138 & 0.779 & 0.327 & 0.985 & 0.013 & 91.0 \\
VADTree & 0.000 & 0.082 & 0.079 & 0.000 & 0.009 & 0.743 & 0.115 & -- & 0.019 & 157.0 \\
VERA & 0.000 & 0.113 & 0.076 & 0.002 & 0.103 & 0.719 & 0.204 & 0.828 & 0.001 & 65.0 \\
ZS Gemma-4 & 0.023 & 0.242 & 0.126 & 0.227 & 0.360 & 0.778 & 0.088 & 1.000 & 0.009 & 18.0 \\
ZS LLaVA-Video & 0.019 & 0.296 & 0.153 & 0.289 & 0.392 & 0.808 & 0.133 & 1.000 & 0.010 & 18.0 \\
ZS Qwen3.5 & \textbf{0.027} & \textbf{0.314} & \textbf{0.157} & \textbf{0.383} & \textbf{0.456} & \textbf{0.815} & 0.124 & 1.000 & 0.013 & 14.0 \\
\bottomrule
\end{tabular}
\renewcommand{\arraystretch}{1}
\end{table*}

\begin{table*}[t]
\centering
\caption{\textbf{Four-dataset mean.} Additional caption, temporal-pointing, verdict-consistency and output statistics for the equal-weight mean over four datasets. Bold marks the highest value for each caption-similarity or pointing metric; VSA, D-2, and Words are diagnostics, not measures with a universally preferred direction.}
\label{tab:supp_extra_macro}
\footnotesize
\setlength{\tabcolsep}{2.75pt}
\renewcommand{\arraystretch}{1.04}
\begin{tabular}{@{}lrrrrrr|rr|rr@{}}
\toprule
\textbf{Method} & \multicolumn{6}{c}{\textbf{Caption similarity}} & \multicolumn{2}{c}{\textbf{Temporal / score}} & \multicolumn{2}{c}{\textbf{Output}} \\
\cmidrule(lr){2-7}\cmidrule(lr){8-9}\cmidrule(l){10-11}
 & \textbf{B4} & \textbf{R-L} & \textbf{MET} & \textbf{CIDEr} & \textbf{BS-F} & \textbf{BERT-sim} & \textbf{Point} & \textbf{VSA} & \textbf{D-2} & \textbf{Words} \\
\midrule
AnomalyRuler & 0.004 & 0.090 & 0.087 & 0.000 & 0.019 & 0.710 & 0.224 & 0.951 & 0.030 & 118.1 \\
AnomalyRuler (API) & 0.004 & 0.087 & 0.082 & 0.000 & -0.004 & 0.705 & 0.326 & 0.968 & 0.005 & 116.4 \\
CoReVAD & 0.024 & \textbf{0.307} & 0.158 & \textbf{0.214} & \textbf{0.445} & \textbf{0.820} & -- & -- & 0.031 & 15.8 \\
CSI-VAD & 0.005 & 0.128 & 0.102 & 0.000 & 0.121 & 0.706 & 0.340 & 1.000 & 0.069 & 72.2 \\
EventVAD & 0.003 & 0.130 & 0.118 & 0.003 & 0.174 & 0.768 & 0.247 & 1.000 & 0.138 & 90.0 \\
Flashback & 0.001 & 0.124 & 0.090 & 0.001 & 0.129 & 0.708 & 0.405 & 1.000 & 0.034 & 31.0 \\
Holmes-VAU & 0.006 & 0.174 & 0.118 & 0.005 & 0.158 & 0.744 & 0.166 & 0.642 & 0.062 & 40.0 \\
LATERN & \textbf{0.026} & 0.232 & \textbf{0.164} & 0.025 & 0.328 & 0.754 & \textbf{0.489} & 0.855 & 0.028 & 33.5 \\
LAVAD & 0.001 & 0.191 & 0.115 & 0.029 & 0.299 & 0.788 & 0.248 & -- & 0.037 & 33.5 \\
QVAD & 0.008 & 0.111 & 0.101 & 0.003 & 0.073 & 0.755 & 0.220 & 0.915 & 0.060 & 130.4 \\
VADTree & 0.002 & 0.079 & 0.082 & 0.000 & 0.025 & 0.738 & 0.168 & -- & 0.058 & 197.0 \\
VERA & 0.001 & 0.096 & 0.067 & 0.001 & 0.056 & 0.686 & 0.226 & 0.904 & 0.003 & 81.0 \\
ZS Gemma-4 & 0.010 & 0.210 & 0.127 & 0.104 & 0.353 & 0.779 & 0.262 & 1.000 & 0.106 & 19.8 \\
ZS LLaVA-Video & 0.015 & 0.264 & 0.159 & 0.128 & 0.349 & 0.799 & 0.207 & 1.000 & 0.110 & 28.2 \\
ZS Qwen3.5 & 0.018 & 0.279 & 0.162 & 0.171 & 0.418 & 0.817 & 0.292 & 1.000 & 0.117 & 19.5 \\
\bottomrule
\end{tabular}
\renewcommand{\arraystretch}{1}
\end{table*}

\paragraph{Reading the metrics together.}
A high reference-overlap score does not by itself demonstrate correct anomaly identification. For example, CoReVAD achieves a BERTScore-F1 of $0.466$ on StreetScene, while its Judge-Same rate is $0.010$ under the separate semantic assessment in the main paper. Conversely, QVAD's event-focused descriptions receive stronger judge correctness despite relatively low token-overlap scores. VSA can equal $1.000$ by construction when the reported score and verdict come from the same binary decision; it therefore measures internal consistency, not independent reliability. Similarly, vocabulary diversity and caption length should not be interpreted as correctness rankings.

\subsection{Four-Dataset Summary of Primary Metrics}
\label{app:macro_primary_metrics}

For completeness, Table~\ref{tab:supp_global_primary} summarizes the nine metrics of the main experiment as four-dataset equal-weight means. The frame-level AUROC and AP are first computed by pooling frames \emph{within} each dataset; the numbers below then average these four dataset-level results. Other columns are likewise averaged across datasets, not pooled over all $504$ events. These metrics reflect different tasks, so the best value in one column need not indicate the best overall anomaly understanding. In particular, high event-level anomaly assertion (Assert) must be considered together with false claims in normal windows (False), as well as semantic agreement. The main paper provides the full per-dataset evaluation.
\begin{table*}[t]
\centering
\caption{\textbf{Four-dataset mean of the nine primary benchmark metrics.} This table complements the per-dataset main-paper results. AUROC/AP are averages of dataset-level frame-micro metrics; BERT-R is rescaled BERTScore recall; Judge-Q uses a $1$--$5$ scale; the remaining rates lie in $[0,1]$. Missing values are not defined for the method. Bold indicates best within each column; False is lower-is-better.}
\label{tab:supp_global_primary}
\footnotesize
\setlength{\tabcolsep}{3pt}
\renewcommand{\arraystretch}{1.04}
\begin{tabular}{@{}lrr|rrrr|rrr@{}}
\toprule
\textbf{Method} & \multicolumn{2}{c}{\textbf{Detection}} & \multicolumn{4}{c}{\textbf{Semantics}} & \multicolumn{3}{c}{\textbf{Localization / assertion}} \\
\cmidrule(lr){2-3}\cmidrule(lr){4-7}\cmidrule(l){8-10}
 & \textbf{AUC} & \textbf{AP} & \textbf{BERT-R} & \textbf{Judge-Q} & \textbf{Judge-Same} & \textbf{Judge-F1} & \textbf{Seg@.5} & \textbf{Assert} & \textbf{False} \\
\midrule
AnomalyRuler & 0.605 & 0.401 & 0.233 & 1.913 & 0.242 & 0.177 & 0.179 & 0.766 & 0.120 \\
AnomalyRuler (API) & 0.647 & \textbf{0.460} & 0.172 & 1.853 & 0.280 & 0.190 & 0.146 & 0.802 & 0.100 \\
CoReVAD & 0.532 & 0.321 & 0.460 & 1.552 & 0.132 & 0.140 & 0.058 & 0.218 & 0.028 \\
CSI-VAD & 0.562 & 0.346 & 0.272 & 1.841 & 0.254 & 0.247 & 0.081 & 0.789 & 0.465 \\
EventVAD & 0.543 & 0.306 & 0.316 & 1.818 & 0.209 & 0.202 & 0.000 & 0.024 & \textbf{0.000} \\
Flashback & 0.592 & 0.393 & 0.273 & 1.656 & 0.161 & 0.171 & 0.057 & 0.190 & 0.004 \\
Holmes-VAU & 0.508 & 0.308 & 0.263 & 1.195 & 0.029 & 0.032 & 0.006 & 0.014 & \textbf{0.000} \\
LATERN & 0.630 & 0.457 & 0.468 & 2.345 & 0.372 & 0.263 & \textbf{0.191} & \textbf{0.918} & 0.497 \\
LAVAD & 0.551 & 0.330 & 0.373 & 1.449 & 0.096 & 0.084 & -- & -- & -- \\
QVAD & \textbf{0.649} & 0.442 & 0.300 & \textbf{2.578} & \textbf{0.434} & \textbf{0.294} & 0.093 & 0.466 & 0.037 \\
VADTree & 0.499 & 0.298 & 0.263 & 2.152 & 0.338 & 0.208 & -- & -- & -- \\
VERA & 0.540 & 0.323 & 0.194 & 1.187 & 0.060 & 0.032 & 0.048 & 0.357 & 0.064 \\
ZS Gemma-4 & 0.516 & 0.297 & 0.406 & 1.621 & 0.143 & 0.123 & 0.050 & 0.148 & 0.014 \\
ZS LLaVA-Video & 0.507 & 0.293 & 0.442 & 1.930 & 0.248 & 0.229 & 0.012 & 0.064 & 0.007 \\
ZS Qwen3.5 & 0.537 & 0.315 & \textbf{0.486} & 2.024 & 0.255 & 0.248 & 0.055 & 0.183 & 0.003 \\
\bottomrule
\end{tabular}
\renewcommand{\arraystretch}{1}
\end{table*}
\subsection{Anomaly-Type Classification Results}
\label{app:extra_type_metrics}

Table~\ref{tab:supp_type_accuracy} gives exact anomaly-type accuracy using the frozen dataset-specific taxonomies and independent classification of GT and method captions (Sec.~\ref{app:judge_taxonomies}). This metric is distinct from Judge-F1: TypeAcc is an event-level exact-label match rate, whereas Judge-F1 macro-averages the classification F1 of only classes occurring in the dataset's GT classifications. Both are automatic, reference-conditioned quantities; the generated category sets are not independently human-validated anomaly ontologies.
\begin{table}[t]
\centering
\caption{\textbf{Exact anomaly-type accuracy} (TypeAcc). Scores are based on the generated frozen taxonomy of each dataset. The final column averages the four dataset-level accuracies equally.}
\label{tab:supp_type_accuracy}
\footnotesize
\setlength{\tabcolsep}{3.3pt}
\begin{tabular}{@{}lrrrrr@{}}
\toprule
\textbf{Method} & \textbf{Av.} & \textbf{ST} & \textbf{SS} & \textbf{CV} & \textbf{Mean} \\
\midrule
AnomalyRuler & 0.383 & 0.469 & 0.063 & 0.180 & 0.274 \\
AnomalyRuler (API) & 0.340 & 0.492 & 0.137 & 0.172 & 0.285 \\
CoReVAD & 0.340 & 0.254 & 0.059 & 0.156 & 0.202 \\
CSI-VAD & \textbf{0.489} & 0.238 & 0.151 & 0.205 & 0.271 \\
EventVAD & \textbf{0.489} & 0.369 & 0.156 & 0.189 & 0.301 \\
Flashback & 0.319 & 0.285 & 0.102 & 0.172 & 0.220 \\
Holmes-VAU & 0.149 & 0.054 & 0.024 & 0.107 & 0.083 \\
LATERN & \textbf{0.489} & \textbf{0.585} & 0.180 & 0.262 & \textbf{0.379} \\
LAVAD & 0.191 & 0.208 & 0.112 & 0.123 & 0.159 \\
QVAD & 0.319 & 0.546 & \textbf{0.278} & \textbf{0.344} & 0.372 \\
VADTree & \textbf{0.489} & 0.469 & 0.059 & 0.115 & 0.283 \\
VERA & 0.106 & 0.038 & 0.034 & 0.115 & 0.073 \\
ZS Gemma-4 & 0.277 & 0.254 & 0.054 & 0.172 & 0.189 \\
ZS LLaVA-Video & 0.298 & 0.423 & 0.151 & 0.221 & 0.273 \\
ZS Qwen3.5 & 0.383 & 0.492 & 0.156 & 0.246 & 0.319 \\
\bottomrule
\end{tabular}
\end{table}

\subsection{Component-Level LLM-Judge Diagnostics}
\label{app:extra_judge_components}

Table~\ref{tab:supp_judge_components} reports the equal-weight mean fraction of judge outputs labeled \texttt{match} for actor, action, object and location. These are descriptive coverage diagnostics rather than human-verified slot accuracies: according to the judge rubric, a component that is not specified by the GT is automatically assigned \texttt{match}. In particular, the object and location rates should not be interpreted as independent confirmation of spatial grounding or object-tracking capability. The component results are consistent with the overall difficulty of accurately describing the action and event-defining relationships.
\begin{table}[t]
\centering
\caption{\textbf{LLM-judge component match fractions.} Equal-weight means across four datasets; unspecified GT components count as matches by rubric design.}
\label{tab:supp_judge_components}
\footnotesize
\setlength{\tabcolsep}{3.5pt}
\begin{tabular}{@{}lrrrr@{}}
\toprule
\textbf{Method} & \textbf{Actor} & \textbf{Action} & \textbf{Object} & \textbf{Location} \\
\midrule
AnomalyRuler & 0.422 & 0.228 & 0.487 & 0.709 \\
AnomalyRuler (API) & 0.351 & 0.182 & 0.430 & 0.578 \\
CoReVAD & 0.405 & 0.142 & 0.300 & 0.352 \\
CSI-VAD & 0.471 & 0.209 & 0.428 & 0.442 \\
EventVAD & 0.404 & 0.208 & 0.440 & 0.607 \\
Flashback & 0.473 & 0.171 & 0.348 & 0.357 \\
Holmes-VAU & 0.344 & 0.065 & 0.246 & 0.352 \\
LATERN & 0.555 & 0.318 & 0.528 & 0.642 \\
LAVAD & 0.314 & 0.104 & 0.243 & 0.320 \\
QVAD & 0.687 & 0.346 & 0.719 & 0.737 \\
VADTree & 0.579 & 0.235 & 0.459 & 0.832 \\
VERA & 0.166 & 0.025 & 0.132 & 0.257 \\
ZS Gemma-4 & 0.247 & 0.106 & 0.305 & 0.429 \\
ZS LLaVA-Video & 0.542 & 0.194 & 0.436 & 0.467 \\
ZS Qwen3.5 & 0.537 & 0.212 & 0.468 & 0.442 \\
\bottomrule
\end{tabular}
\end{table}

\subsection{Text-Only Anomaly-Assertion Reassessment}
\label{app:extra_claim_diagnostics}

We separately reassess the anomaly assertions in the cleaned caption text of LATERN and CoReVAD using the GT-free judge rule detailed in Sec.~\ref{app:verdict_reassessment}. Across both methods, the reassessment covers $20{,}308$ GT-event candidate windows and $3{,}825$ sampled clean normal windows. Table~\ref{tab:supp_reassessed_claims} reports the fraction of the sampled normal captions that the judge considers to assert an anomaly. Unlike the primary False metric, these measurements use a different text-interpretation rule and a fixed sample of normal windows. Therefore, the rates must not be compared as an improvement over the main-paper False values, and the original Assert, False, Seg@0.5, and VSA measurements are not overwritten.
\begin{table}[t]
\centering
\caption{\textbf{Judge-reassessed false anomaly assertions in clean normal windows.} Caption-only diagnostic; each dataset sample was fixed with seed 0.}
\label{tab:supp_reassessed_claims}
\footnotesize
\setlength{\tabcolsep}{4pt}
\begin{tabular}{@{}llrr@{}}
\toprule
\textbf{Method} & \textbf{Dataset} & \textbf{Windows} & \textbf{Rate $\downarrow$} \\
\midrule
CoReVAD & Avenue & 325 & 0.000 \\
CoReVAD & ShanghaiTech & 500 & 0.008 \\
CoReVAD & StreetScene & 500 & 0.020 \\
CoReVAD & ComplexVAD & 500 & 0.002 \\
\midrule
LATERN & Avenue & 500 & 0.008 \\
LATERN & ShanghaiTech & 500 & 0.030 \\
LATERN & StreetScene & 500 & 0.016 \\
LATERN & ComplexVAD & 500 & 0.120 \\
\bottomrule
\end{tabular}
\end{table}

\paragraph{Metric availability and scope.}
The finalized numerical report supplies segment recall at tIoU $0.5$ in the main comparison, but does not include completed results at tIoU $0.3$ or $0.7$; these values are therefore not presented here. Quantitative region- or track-level anomaly localization metrics such as RBDC/TBDC are likewise not reported because the evaluated methods do not export compatible spatial anomaly predictions. The additional results above describe completed caption, temporal, verdict and judge outputs only.

% SceneVAU-Bench supplementary material: Section E.
% Qualitative evidence comes exclusively from the supplied fig2.zip/fig4.zip archives.
% Source frame numbers and quoted caption text are reproduced as recorded.
% Requires \usepackage{graphicx,booktabs} in the CVPR supplement preamble.
% Place the three PDF assets in figures/ before compiling.

\section{Additional Qualitative Examples}
\label{app:qualitative_examples}

We provide further examples of the human-verified annotations and prediction errors underlying the quantitative results. The sampled frames and quoted captions are taken from the curated source records. Frame numbers are zero-based. Where visual overlays appear, they reproduce the available ground-truth spatial annotations; they are not predicted localizations from the evaluated methods. These examples illustrate distinct failure modes rather than a representative frequency distribution.

\subsection{Human-Verified Anomaly Descriptions}
\label{app:additional_annotation_examples}

\begin{figure*}[t]
    \centering
    \includegraphics[width=\textwidth]{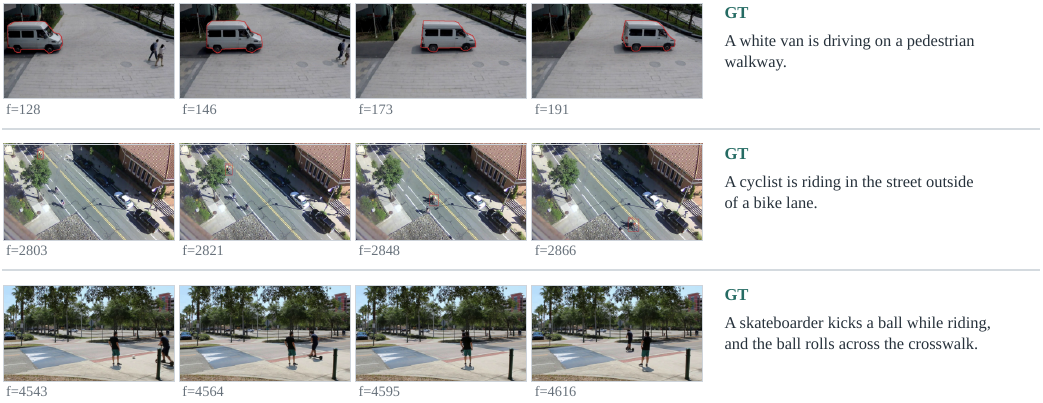}
    \caption{\textbf{Additional SceneVAU-Bench annotations.} \textbf{Top:} ShanghaiTech, a white van driving on a pedestrian walkway (source anomaly-mask overlay). \textbf{Middle:} StreetScene, a cyclist moving outside the designated bike lane (source track-box overlay). \textbf{Bottom:} ComplexVAD, a skateboarder kicking a ball across a crosswalk (unaltered source frames, without spatial overlays). The descriptions marked GT are the final human-verified event captions; frame numbers are source-video indices.}
    \label{fig:supp_annotation_gallery}
\end{figure*}

Figure~\ref{fig:supp_annotation_gallery} shows three additional annotations. In ShanghaiTech, a van enters a pedestrian walkway; the red outline corresponds to the dataset's pixel-level anomaly mask. In StreetScene, the anomalous cyclist is associated with a tracked bounding box across the sampled frames, and the final caption specifies that the cyclist rides outside the designated bike lane. In ComplexVAD, the description identifies the interaction between a skateboarder and a ball rather than merely listing objects in the scene. The ComplexVAD example retains object references and temporal ranges in its annotation record, but the sampled images do not provide ground-truth per-frame boxes for those objects.

Table~\ref{tab:supp_caption_revision_examples} provides examples of the three caption-curation outcomes, including an Avenue annotation whose original frame files were not included in the curated figure archive. In the StreetScene example, the candidate incorrectly specifies wrong-way cycling inside a bike lane, whereas the final caption identifies riding outside the lane. In the ComplexVAD example, the candidate notices the ball but fails to describe the skateboarder's action. These comparisons help explain why caption review requires checking the event itself rather than relying only on fluent object and action descriptions.

\begin{table*}[t]
\centering
\caption{\textbf{Examples of annotation curation.} Candidate descriptions and final GT captions are copied from the curated annotation records. The provenance categories describe the adopted caption; for some datasets, candidate-source attribution was reconstructed by textual comparison rather than an original editing log (Sec.~\ref{app:annotation_provenance}).}
\label{tab:supp_caption_revision_examples}
\footnotesize
\setlength{\tabcolsep}{4pt}
\renewcommand{\arraystretch}{1.13}
\begin{tabular}{@{}p{1.9cm}p{6.25cm}p{6.65cm}@{}}
\toprule
\textbf{Dataset / provenance} & \textbf{Original candidate} & \textbf{Final human-verified caption} \\
\midrule
Avenue / unchanged & A child in red is running erratically across the walkway. & A child in red is running erratically across the walkway. \\
\addlinespace[2pt]
StreetScene / edited & The highlighted cyclist is riding wrong-way against the flow of traffic in the designated bike lane. & A cyclist is riding in the street outside of a bike lane. \\
\addlinespace[2pt]
ComplexVAD / manual & A person on a scooter rides past a white ball on the ground, which remains stationary and unattended. & A skateboarder kicks a ball while riding, and the ball rolls across the crosswalk. \\
\bottomrule
\end{tabular}
\renewcommand{\arraystretch}{1}
\end{table*}

\subsection{Semantic and Scene-Context Errors}
\label{app:qualitative_semantic_context}

\begin{figure*}[t]
    \centering
    \includegraphics[width=\textwidth]{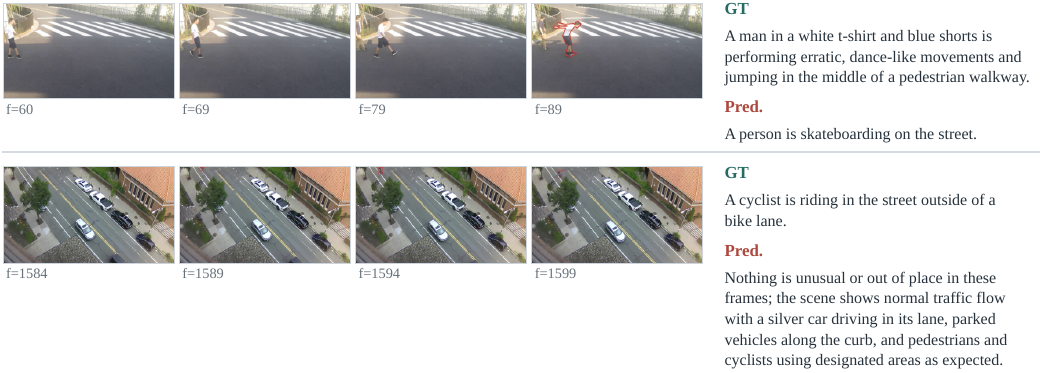}
    \caption{\textbf{Additional semantic and contextual failures.} \textbf{Top (ShanghaiTech, CoReVAD):} The prediction describes skateboarding instead of a person's erratic, dance-like movements. \textbf{Bottom (StreetScene, LATERN):} The caption mentions cyclists but labels the scene normal even though the annotated cyclist is outside the bike lane. GT and Pred. reproduce the respective ground-truth and selected method captions verbatim.}
    \label{fig:supp_semantic_context}
\end{figure*}

Figure~\ref{fig:supp_semantic_context} illustrates two failures that arise for different reasons. In the ShanghaiTech example, CoReVAD asserts an anomaly but describes skateboarding instead of the annotated erratic, dance-like movement. Its anomalous assertion alone is therefore insufficient to establish semantic correctness. In the StreetScene example, LATERN mentions cyclists but explicitly declares normal traffic, missing the contextual violation of riding outside the bike lane. These cases complement the main-paper discussion of event identity and scene-dependent abnormality.

\subsection{Object and Event Attribution Errors}
\label{app:qualitative_object_grounding}

\begin{figure*}[t]
    \centering
    \includegraphics[width=\textwidth]{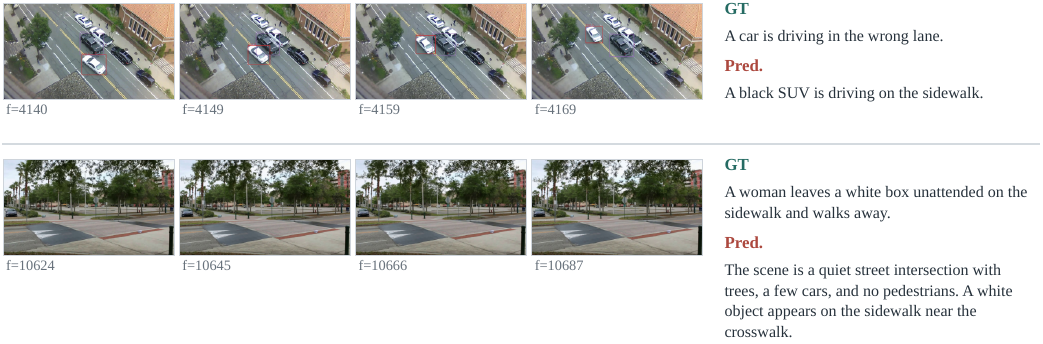}
    \caption{\textbf{Object and event attribution failures.} \textbf{Top (StreetScene, CoReVAD):} The caption misidentifies wrong-lane driving as sidewalk driving. \textbf{Bottom (ComplexVAD, zero-shot LLaVA-Video):} The caption mentions a white object but omits the person abandoning the box on the sidewalk. GT and Pred. are reproduced verbatim from the curated records. The red boxes in the StreetScene frames originate from source spatial annotations, not from CoReVAD predictions.}
    \label{fig:supp_object_grounding}
\end{figure*}

Object identification alone does not determine whether a caption describes the correct anomalous event. In Fig.~\ref{fig:supp_object_grounding}, CoReVAD describes a vehicle on a sidewalk instead of the annotated car driving in the wrong lane. In ComplexVAD, the LLaVA-Video baseline mentions a white object near a crosswalk but does not identify the person leaving the box behind, which is the central event-defining interaction. These examples illustrate why semantically related scene descriptions can remain incomplete or incorrect at the event level. They do not imply that either evaluated method outputs ground-truth-aligned spatial predictions.

\subsection{Examples of Temporal Caption Misalignment}
\label{app:qualitative_temporal}

Methods can mention a related activity in a different prediction window without producing an adequate description in the window selected for the annotated event. Table~\ref{tab:supp_temporal_examples} provides four cases identified in the curated qualitative records. The additional windows are reported only to illustrate the temporal sensitivity of event-level caption evaluation; their presence is \emph{not} counted as a correct description of the reference event. In particular, identifying a bicycle or a throwing action elsewhere does not by itself establish the correct actor, interaction, or temporal localization.

\begin{table*}[t]
\centering
\caption{\textbf{Temporal caption-selection examples.} GT intervals have inclusive endpoints $[s,e]$; method windows are half-open $[s,e)$. The ``other window'' contains related terms, not necessarily a correct description of the GT event. These source cases are diagnostic examples rather than additional evaluation metrics.}
\label{tab:supp_temporal_examples}
\footnotesize
\setlength{\tabcolsep}{5pt}
\renewcommand{\arraystretch}{1.12}
\begin{tabular}{@{}llccc p{5.2cm}@{}}
\toprule
\textbf{Dataset} & \textbf{Method} & \textbf{GT event} & \textbf{Selected} & \textbf{Other window} & \textbf{Related content appearing elsewhere} \\
\midrule
Avenue & CoReVAD & 0--63 & 0--30 & 120--150 & A person dancing near a pillar is mentioned after the annotated event. \\
ShanghaiTech & LAVAD & 128--191 & 144--160 & 32--48 & Throwing and catching a frisbee is mentioned before the annotated event. \\
StreetScene & ZS LLaVA-Video & 1543--1555 & 1500--1560 & 1560--1620 & A cyclist crossing the street is described in a later window. \\
ComplexVAD & EventVAD & 3851--4624 & 3972--4131 & 3386--3972 & A bicycle is mentioned earlier, without the annotated two-person riding interaction. \\
\bottomrule
\end{tabular}
\renewcommand{\arraystretch}{1}
\end{table*}